%% file: main.tex
\documentclass[10pt,twocolumn,letterpaper]{article}

\usepackage[pagenumbers]{cvpr} 

\usepackage{amsmath}
\usepackage{amssymb}
\usepackage{bm}
\usepackage{multirow, colortbl}
\usepackage{dsfont}
\usepackage{graphicx}

\newcommand{\Xin}{\mathcal{X}_{\mathrm{in}}}
\newcommand{\Xout}{\mathcal{X}_{\mathrm{out}}}
\newcommand{\Xcor}{\mathcal{X}_{\mathrm{in}}^{\checkmark}}
\newcommand{\Xmis}{\mathcal{X}_{\mathrm{in}}^{\times}}
\newcommand{\ind}{\mathds{1}}

\input{preamble}
\definecolor{cvprblue}{rgb}{0.21,0.49,0.74}
\usepackage[pagebackref,breaklinks,colorlinks,allcolors=cvprblue]{hyperref}

\def\confName{CVPR}
\def\confYear{2026}

\title{CoRE: Training-Free Failure Detection for Zero-Shot Vision-Language Models}

\author{
Minjeong Kim$^{1}$
Sungyong Baik$^{1,2\dagger}$\\
$^{1}$Dept. of Artificial Intelligence, Hanyang University\\
$^{2}$Dept. of Data Science, Hanyang University\\
{\tt\small \{mjkim0720,dsybaik\}@hanyang.ac.kr}
}

\begin{document}
\maketitle
\begingroup
\renewcommand{\thefootnote}{}
\footnotetext{$^\dagger$Corresponding author.}
\endgroup

\raggedbottom

\input{sec/0_abstract}    
\input{sec/1_introduction}

\input{sec/2_related_works}

\input{sec/3_method}

\input{sec/4_experiment}

\input{sec/5_ablation_and_analyses}

\input{sec/6_conclusion}

\clearpage

{
    \small
    \bibliographystyle{ieeenat_fullname}
    \bibliography{main}
}

\clearpage
\input{sec/X_suppl}


\end{document}

%% file: sec/0_abstract.tex
\begin{abstract}
When vision-language models (VLMs) are deployed in safety-critical applications, only correctly classified predictions can be safely acted upon. 
However, existing research has largely addressed prediction reliability through two separate problems, where out-of-distribution (OOD) detection determines whether an input falls outside the predefined label space, whereas misclassification detection identifies incorrectly classified in-distribution (ID) inputs.
A failure-detection framework is therefore required to distinguish correctly classified ID inputs from both misclassified ID and OOD inputs. 
We propose CoRE (Collapse via Removal-induced Entropy), a training-free post-hoc score for failure detection with frozen CLIP models. 
CoRE exploits the observation that removing the top-1 class and renormalizing the remaining predictive distribution tends to induce a larger entropy change for correctly classified inputs than for misclassified ID or OOD inputs, and computes this change over only the top-k candidate classes to suppress dilution from the long tail of low-ranked classes in large label spaces. 
The candidate set size is estimated offline from a subset of labeled ID training data and kept fixed during inference.
As a post-hoc method requiring a single forward pass and no model training, CoRE achieves highly competitive failure detection performance on ImageNet-1k across both standard and OpenOOD benchmarks, reducing the average FPR95 by 6.12 and improving the average AUROC by 1.27 over the strongest baseline on the standard benchmark with ViT-B/16.
\end{abstract}

%% file: sec/1_introduction.tex
\section{Introduction}
\label{sec:intro}

Vision-language models (VLMs) such as CLIP~\citep{clip} have enabled zero-shot classification, where a model pre-trained on web-scale image-text pairs can be deployed to an arbitrary set of target classes simply by providing their names as text prompts. 
This training-free deployability, however, makes the reliability problem more severe rather than less. 
Because the label set is specified at deployment time rather than fixed during training, a zero-shot classifier is exposed to arbitrary target classes and arbitrary inputs, without a task-specific stage in which its failure modes could be examined beforehand. 
In practice, the zero-shot accuracy of CLIP on ImageNet-1k remains far from perfect, which implies that a substantial fraction of its predictions are wrong. 
In safety-critical applications such as autonomous driving~\cite{autonomousdriving} and medical diagnosis~\cite{medical}, acting upon such wrong predictions can lead to catastrophic consequences.
In these settings, the only predictions that a deployed system should accept are the correct ones.

\begin{figure}[t]
\centering
\includegraphics[width=1\columnwidth]{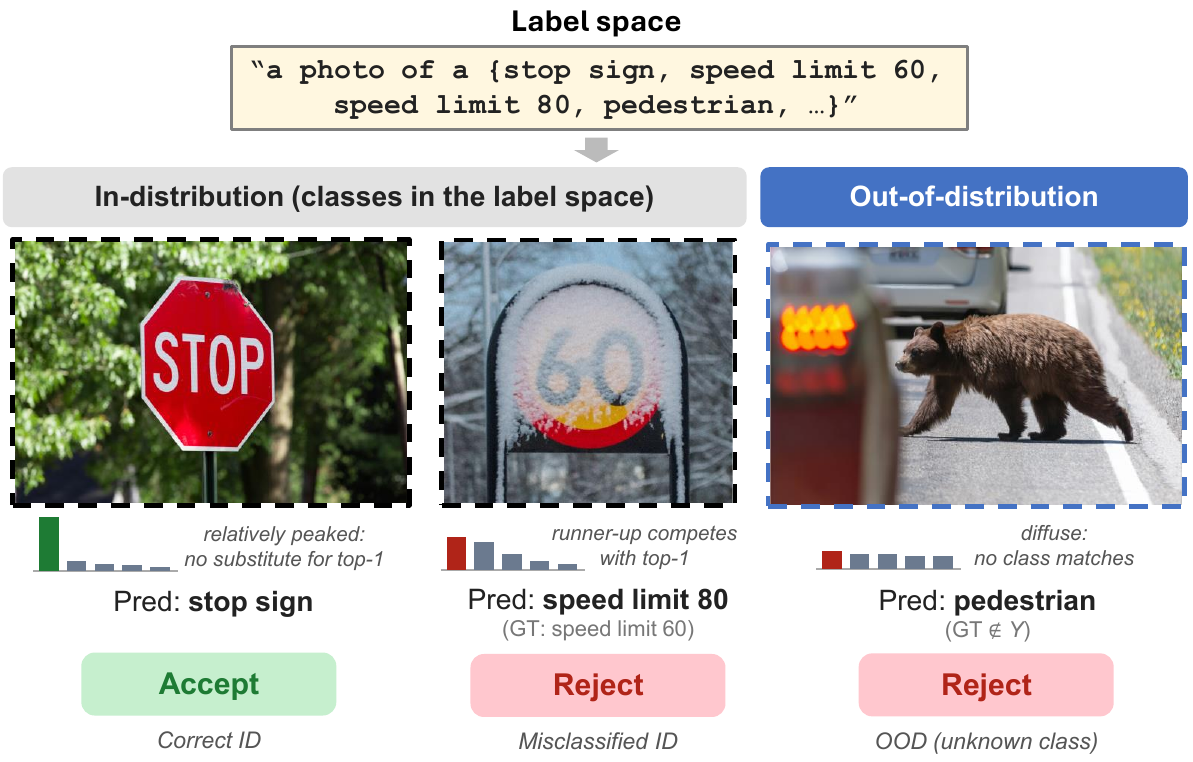} 
\caption{Three cases faced by a zero-shot VLM classifier at deployment. Only correct ID predictions, characterized by a relatively peaked distribution with no substitute for the top-1 class, should be accepted, while misclassified ID and OOD inputs must both be rejected despite their different causes.}
\label{fig:intro_fig}
\end{figure}

Prediction failures of a classifier can fall into two categories, namely misclassified in-distribution (ID) samples and out-of-distribution (OOD) samples. 
For a VLM classifier, the two failures arise from different causes, as a misclassified ID sample fails because the model is confused among the given candidate classes, whereas an OOD sample fails because no correct answer exists among the candidates in the first place (Figure~\ref{fig:intro_fig}). 
Reflecting this difference in cause, prior work has treated the two as separate problems, misclassification detection (MisD)~\cite{vilu, lmn, orca, fsmisd, icpe} and OOD detection~\cite{mcm, glmcm, cma, mod, setar}. 
From a deployment perspective, however, both are simply failures whose predictions must not be trusted, regardless of why they occurred.
This observation leads to the problem of failure detection, also referred to as selective classification with OOD detection (SCOD), which regards both misclassified ID and OOD samples as failures to be rejected while accepting only correctly classified ID samples~\cite{msood, oodnotall, openmix, rcl, devil, scodsirc, fdshift}. 
However, existing approaches rely on additional training~\cite{rcl, oodnotall, openmix}, auxiliary outlier data~\cite{openmix}, or reference samples~\cite{devil}. 
Failure detection for vision-language models remains largely under-explored.

A natural attempt would be to build a separate detector for each failure type and combine their scores. 
However, this decomposition suffers from several problems.
MisD and OOD scores differ in scale and distribution, and the weighting that best fuses them depends on the type of OOD encountered at deployment. 
A trade-off between the two objectives~\cite{rcl} can also arise, as an OOD score is designed to accept whatever looks ID and therefore pushes confidently misclassified ID samples toward acceptance, while a MisD score pushes the same samples toward rejection, so mixing them can degrade what each score was originally good at. 

In this paper, we instead invert the question.
Rather than modeling each cause of failure, we ask what characterizes the only samples that should pass, namely the correctly classified ID samples.
Two prior observations guide this question.
Correctly classified samples tend to have a higher maximum softmax probability than misclassified or OOD samples~\cite{msp}, and in CLIP the cosine similarities of an OOD input are nearly uniform across the ID classes~\cite{mcm}.
Our key insight is that the two failure types differ in cause but share a common symptom, as a confused ID sample spreads its probability mass over a few semantically neighboring classes and an OOD sample concentrates its mass nowhere with confidence, whereas correct ID samples exhibit a relatively peaked local structure in which the top-1 class dominates its competitors more decisively, a tendency we verify in our setting in Sec.~\ref{sec:method_motiv} (Table~\ref{tab:obs}).
This insight leads to a simple test, namely removing the predicted top-1 class from the candidate set and observing how much the remaining probability structure collapses.
For a correct ID sample, no class can substitute for the removed top-1, so the distribution flattens markedly, while for both failure types the change is smaller, because a competitive runner-up takes over the vacated peak or no class was strongly matched in the first place.
Correct ID samples thus undergo the largest collapse, and we quantify this collapse as a single failure detection score.
Extensive experiments on ImageNet-1k across both the standard and OpenOOD benchmarks show that, under the unified temperature protocol of MCM~\cite{mcm} ($\tau{=}1$), our method achieves the best average performance among existing scores with two CLIP backbones.

Our contributions are summarized as follows.
\begin{itemize}
    \item We formalize failure detection for zero-shot classification with frozen CLIP, where both misclassified ID and OOD samples are rejected with a single score and without any model training. To the best of our knowledge, this is the first training-free post-hoc approach to failure detection for VLMs. 
    \item We propose CoRE (Collapse via Removal-induced Entropy), a novel score built on the insight that failure is revealed by how much the residual probability structure collapses once the top-1 class is removed, quantifying this collapse as the entropy difference of the similarity distribution before and after the removal.
    \item Experiments on both the standard and OpenOOD benchmarks show that our method achieves strong failure detection performance without additional model training, auxiliary samples at inference, input augmentation, or additional model forward passes.
\end{itemize}

%% file: sec/2_related_works.tex
\section{Related Work}
\label{sec:rel_work}

\subsection{Out-of-Distribution Detection}
Out-of-distribution (OOD) detection aims to identify test inputs that fall outside the predefined label space. 
Under the generalized OOD detection framework~\cite{oodsurvey}, anomaly detection (AD) shares a closely related objective of identifying deviations from an established notion of normality. 
This perspective has been extensively explored across diverse modalities, including industrial images~\cite{patchcore,winclip,sanflow,anoco,anomalyeditor}, 3D point clouds~\cite{real3dad,mars}, and time series~\cite{anomalytransformer,tsad}. 
We adopt a similar perspective for failure detection by characterizing the predictive behavior of correctly classified ID samples and identifying deviations from this behavior, which may arise from either misclassification or semantic distribution shift.

A large body of work has addressed OOD detection by designing post-hoc confidence scores that summarize a static shape of the model output or its internal features on top of a trained classifier~\cite{msp}.
These scores share the empirical premise that a classifier produces larger outputs for ID inputs than for OOD inputs. MSP~\cite{msp} uses the maximum softmax probability, which tends to be higher for correctly classified inputs, MaxLogit~\cite{maxlogit} uses the maximum logit before the softmax, and Energy~\cite{energy} uses the log-sum-exp of all logits, which is larger for ID inputs. 
The same tendency has been reported for internal features, where the norm of the hidden feature vector is larger for ID inputs than for OOD inputs and has been interpreted as the confidence of a classifier implicit in that layer~\cite{featurenorm}. 
Other scores summarize more of the output or feature structure, as GEN~\cite{gen} computes a generalized entropy over the top probabilities, and RankFeat~\cite{rankfeat} removes the dominant rank-1 component from intermediate features.
Despite their effectiveness, these methods are not designed to separate correct predictions from incorrect ones within ID data, and improving OOD detection in this way often comes at the cost of exactly that separation~\cite{scodsirc}.
Moreover, they assume a supervised classifier with a closed set of classes, so their underlying assumptions may not transfer to the zero-shot VLM setting, and they cannot exploit the language modality.

More recently, zero-shot OOD detection has been built on the image-text alignment of CLIP. MCM~\cite{mcm} reports that the cosine similarities of an OOD input are nearly uniform across the ID classes and accordingly takes the maximum softmax value over image-text similarities, GL-MCM~\cite{glmcm} additionally exploits local patch features, MoD~\cite{mod} fuses scores from multiple layers, and LogitGap~\cite{logitgap} measures the gap between the top-1 logit and the average of the remaining top logits.
Other methods keep the score fixed and instead expand the comparison space, where CMA~\cite{cma} and TAG~\cite{tag} add extra candidates or augmented prompts on the text side, while CoVer~\cite{cover} relies on augmented views of the input image, which introduces extra cost and makes their performance vary with the choice of the added components.
These methods share the same blind spot, as every ID sample is treated as a sample to accept and their scores ultimately depend on how large the top-1 similarity is, which makes them unable to reject ID samples that are confidently wrong.

\subsection{Misclassification Detection}
Misclassification detection (MisD), also known as failure prediction or selective classification, aims to identify ID samples that the model classifies incorrectly~\cite{msp}. 
The field implicitly assumes a closed world in which every test input belongs to one of the known classes, so OOD inputs are simply not considered. 
For vision-language models, MisD is still in an early stage, and existing methods typically require additional training or additional components at inference.
ViLU~\cite{vilu} and LMN~\cite{lmn} require additional training on the target dataset, ICPE~\cite{icpe} assumes access to ID samples at test time, TrustVLM~\cite{trustvlm} depends on an additional vision encoder, and ORCA~\cite{orca} requires dataset-specific human annotations.
These requirements add training or inference-time cost on top of the frozen model, and the closed-world assumption leaves these methods unprepared for realistic deployment where OOD inputs arrive mixed with ID inputs.

\subsection{Failure Detection}
Failure detection (FD) regards both misclassified ID samples and OOD samples as failures and aims to accept only correctly classified ID samples~\cite{fdshift, oodnotall, rcl, msood, openmix, devil, scodsirc}. 
The same problem has also been studied under the names of unified failure detection~\citep{rcl} and selective classification in the presence of out-of-distribution data (SCOD)~\citep{scodsirc}, and we use the term failure detection throughout this paper. 
Most existing methods for this problem again require additional training, auxiliary outlier data, or reference samples at test time. 
RCL~\cite{rcl} continually fine-tunes a pretrained classifier to balance the two detection abilities, OpenMix~\cite{openmix} requires auxiliary outlier data together with additional training, and FS-KNNS~\cite{devil} assumes access to a few OOD reference samples at test time. 
SIRC~\cite{scodsirc} is a post-hoc method, but it combines two different kinds of scores, and its combination parameters are set based on feature statistics that hold only for supervised classifiers. 
The design inherits the difficulty of fusing two scores discussed earlier. 
More importantly, all of these methods target supervised classifiers, and failure detection on frozen vision-language models remains largely under-explored. 
Concurrently with our work, FailSAE~\cite{failsae} predicts failures of CLIP from sparse autoencoder features, but it trains a failure-aware sparse autoencoder and a prediction head on a dedicated failure dataset, whereas our score requires no training.
To the best of our knowledge, CoRE is the first score designed for failure detection in the zero-shot VLM setting that requires neither model training nor ID data at inference.

%% file: sec/3_method.tex
\section{Methods}

\subsection{Preliminaries}
\label{sec:prelim}
\subsubsection{Problem Statement: Failure Detection.}
Failure detection asks a deployed model to withhold its prediction whenever that prediction cannot be trusted, irrespective of the underlying cause.
Let $f$ be a classifier over the ID label space $\mathcal{Y}=\{1,\dots,C\}$ with prediction $\hat{y}(\bm{x})$, and let the test stream contain both ID inputs $\Xin$ and OOD inputs $\Xout$ whose semantics fall outside $\mathcal{Y}$. 
Only the correctly classified ID inputs, $\Xcor=\{\bm{x}\in\Xin:\hat{y}(\bm{x})=y\}$, are regarded as safe predictions, while the misclassified ones $\Xmis$ and all OOD inputs $\Xout$ must be rejected alike.
Given a confidence score $S$ and a threshold $\delta$, the model accepts or rejects its own prediction through
\begin{equation}
    g(\bm{x})=
    \begin{cases}
        1 \ \ (\text{accept}), & \text{if } S(\bm{x})\geq\delta,\\[2pt]
        0 \ \ (\text{reject}), & \text{if } S(\bm{x})<\delta,
    \end{cases}
\end{equation}
and the objective is a score $S$ under which $g$ accepts exactly $\Xcor$ while rejecting $\Xmis\cup\Xout$.

\subsubsection{Failure Detection with Vision-Language Models.}
We study failure detection for a frozen vision-language model (VLM) performing zero-shot classification. 
Given a CLIP-style image encoder $\phi_{I}$ and text encoder $\phi_{T}$, each class $c\in\mathcal{Y}$ is described by a prompt $t_{c}$ (e.g., ``\texttt{a photo of a [CLASS]}''). 

For an input $\bm{x}$, the class-wise similarity and the resulting probability are
\begin{equation}
    z_{c}=\cos\!\big(\phi_{I}(\bm{x}),\,\phi_{T}(t_{c})\big),
    \quad
    p_{c}=\frac{\exp(z_{c}/\tau)}{\sum_{j=1}^{C}\exp(z_{j}/\tau)},
\end{equation}
and the prediction is $\hat{y}(\bm{x})=\arg\max_{c}p_{c}(\bm{x})$, where $\tau$ is a temperature parameter.

Our goal is to design a \emph{post-hoc, training-free} score $S$ that is computed solely from $p(x)=[\,p_{1}(x),\dots,p_{C}(x)\,]$, requiring neither fine-tuning, nor access to the ID training set at test time.

\subsection{Distribution Collapse after Top-1 Removal}
\subsubsection{Motivation and Observation.}
\label{sec:method_motiv}
\begin{figure*}[t]
\centering
\includegraphics[width=0.8\textwidth]{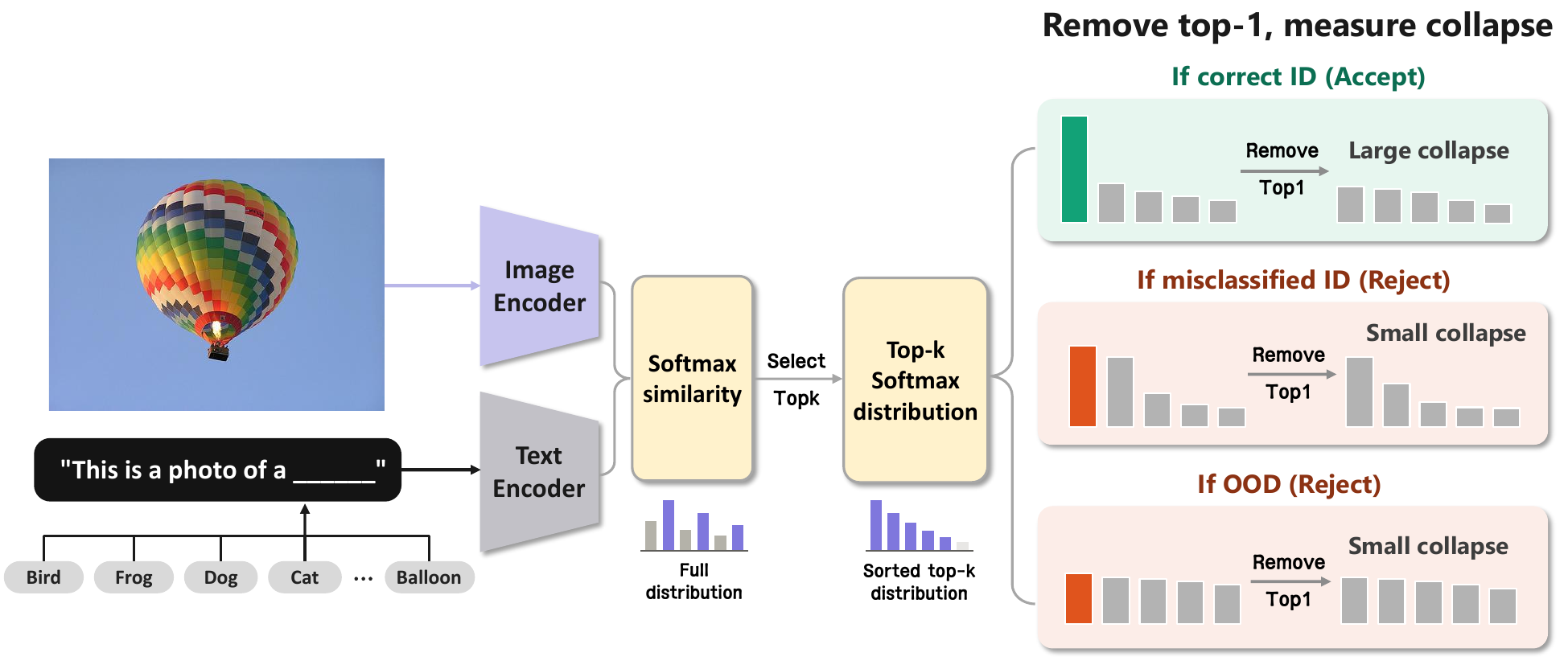} 
\caption{Given a frozen CLIP model, the softmax similarity between the image and class prompts is computed, and only the top-k candidate classes are retained to form a sorted top-k distribution. CoRE then removes the top-1 class, includes the (k+1)-th ranked class to maintain the candidate set size, and measures how strongly the residual distribution collapses. Correctly classified ID samples exhibit a large collapse, as no remaining class can substitute for the removed prediction, whereas misclassified ID and OOD samples show small collapse and are rejected.}
\label{fig:main_fig}
\end{figure*}

Our method starts from the observation that whether a prediction can be trusted is reflected in how strongly the probability structure over the remaining classes collapses once the predicted class is removed (Figure~\ref{fig:main_fig}).
Correct predictions tend to concentrate their mass on a single class for which no comparable substitute is available, in line with the higher maximum softmax probability reported for correctly classified samples~\cite{msp}, so that removing it tends to leave a considerably flatter residual distribution.
A misclassified ID sample instead spreads its mass over a few semantically neighboring classes, so that the runner-up takes over the vacated peak and more of the structure survives, whereas an OOD sample often lacks a dominant class in the first place, consistent with the nearly uniform cosine similarities reported for OOD inputs in CLIP~\cite{mcm}, so that little structure is left to collapse.
Table~\ref{tab:obs} supports this tendency on ImageNet-1k with CLIP ViT-B/16, where we measure for each group the entropy change induced by the removal, namely the score of Eq.~\eqref{eq:score} computed with the top-$k$ entropies of Eq.~\eqref{eq:topk}.
The median change of correctly classified ID samples is $2.1\times$ that of misclassified ID samples and $5.3\times$ that of OOD samples, and its lower quartile exceeds the median of the former and the upper quartile of the latter. 
Since the softmax at $\tau=1$ is close to uniform, the absolute magnitude of this change is small, but a detection score depends only on how samples are ranked, and correctly classified ID samples tend to be ranked above both failure types.
We therefore quantify the reliability of a prediction by the amount of distributional change induced by removing the predicted class.
Full statistics are provided in the supplementary material.

\begin{table}[t]
\centering
\small
\setlength{\tabcolsep}{1pt}
\begin{tabular}{lcccc}
\toprule
 & \multicolumn{2}{c}{Distance from uniform} & \multicolumn{2}{c}{Change $S = H_1 - H_0$} \\
\cmidrule(lr){2-3} \cmidrule(lr){4-5}
Group & Before & After & Mean & Median [Q25, Q75] \\
\midrule
Correct ID       & 2.82 & 1.71 & \textbf{1.11} & \textbf{1.00} [0.62, 1.47] \\
Misclassified ID & 2.36 & 1.78 & 0.57 & 0.47 [0.25, 0.78] \\
OOD              & 0.91 & 0.64 & 0.27 & 0.19 [0.10, 0.33] \\
\bottomrule
\end{tabular}
\caption{Group-wise entropy change after top-1 removal (CLIP ViT-B/16, ImageNet-1k, $k=35$, $\tau=1$). Before and After denote the mean entropy gaps $\log_2 k-H_0$ and $\log_2 k-H_1$, respectively. All values are in $10^{-4}$ bits.}
\label{tab:obs}
\end{table}

\subsubsection{Proposed Score.}
\label{sec:method_score}
Let $\bm{p}(\bm{x})=[\,p_{1}(\bm{x}),\dots,p_{C}(\bm{x})\,]$ denote the class probability distribution defined in Eq.~(2), and let $\hat{y}(\bm{x})$ be the predicted class.
We characterize a prediction by comparing the shape of this distribution before and after the predicted class is taken away.
We measure this shape with the entropy, which is computed from all class probabilities and therefore reflects how the mass is spread among the competitors of the predicted class, information that the maximum probability or the gap between the top two classes does not carry.
A comparison with margin-based scores is provided in the supplementary material.
The first quantity is the Shannon entropy of the distribution itself,
\begin{equation}
    H_{0}(\bm{x})=-\sum_{c=1}^{C}p_{c}(\bm{x})\log_{2} p_{c}(\bm{x}),
\end{equation}
where the logarithm is taken in base two so that entropies are measured in bits.
Removing the predicted class and renormalizing the remaining probabilities yields a residual distribution $\bm{q}(\bm{x})$, whose entropy describes the structure that survives the removal,
\begin{equation}
\begin{aligned}
    q_{c}(\bm{x}) &= \frac{p_{c}(\bm{x})}{1-p_{\hat{y}}(\bm{x})},
    \qquad c\in\mathcal{Y}\setminus\{\hat{y}(\bm{x})\}, \\[4pt]
    H_{1}(\bm{x}) &= -\sum_{c\neq\hat{y}(\bm{x})} q_{c}(\bm{x})\log_{2} q_{c}(\bm{x}).
\end{aligned}
\end{equation}
The proposed score, which we call CoRE, is the resulting change in entropy,
\begin{equation}
    S(\bm{x})=H_{1}(\bm{x})-H_{0}(\bm{x}).
    \label{eq:score}
\end{equation}
A large value indicates that the predicted class alone governed the distribution and that no remaining class is able to take its place, whereas a small value indicates that the residual classes retain their structure without it.
Thresholding $S$ as in Eq.~(1) therefore aims to accept only correctly classified ID inputs and rejects both types of failure under a single criterion.
The score is obtained from $\bm{p}(\bm{x})$ alone with a single forward pass, which keeps it entirely post-hoc.

Equations~(3) and (4) define the collapse over the entire label space. 
In Sec.~\ref{sec:method_topk_dist} we instead evaluate both entropies over a fixed number of top-ranked classes, and this truncated form is the CoRE score we use throughout the paper.

\subsection{Localizing the Collapse}
\label{sec:method_topk_dist}
\subsubsection{Measuring the Collapse over Candidate Classes.}
Evaluating Eqs.~(3) and (4) over the entire label space treats every class as an equally meaningful part of the comparison.
As the label space becomes large, however, the vast majority of classes are ranked far below the prediction and bear no relation to the input, so that their contribution to both entropies is essentially unrelated to whether the prediction is correct.
Because these tail classes are numerous, their aggregate contribution can obscure the redistribution among the few classes the model actually finds plausible, which is precisely where the distinction between a correct prediction and a failure resides.
Prior work on OOD detection has observed that low-probability tail classes~\cite{gen} and inactive logits~\cite{logitgap} introduce noise into detection scores, and our results in the supplementary material show that the same holds for failure detection.
We therefore confine the measurement to the classes that compete for the prediction.

Let $p_{(1)}(\bm{x})\geq p_{(2)}(\bm{x})\geq\dots\geq p_{(C)}(\bm{x})$ denote the class probabilities sorted in descending order, and let $k$ be the size of the candidate set.
We evaluate $H_{0}$ over the $k$ highest ranked classes and $H_{1}$ over the $k$ classes that remain highest once the predicted class is removed, namely the classes ranked from second to $(k{+}1)$-th (Figure~\ref{fig:main_fig}),

\begin{equation}
\begin{aligned}
    \tilde{p}_{i}(\bm{x}) &= \frac{p_{(i)}(\bm{x})}{\sum_{j=1}^{k}p_{(j)}(\bm{x})}, &
    \tilde{q}_{i}(\bm{x}) &= \frac{p_{(i+1)}(\bm{x})}{\sum_{j=2}^{k+1}p_{(j)}(\bm{x})}, \\
    H_{0}(\bm{x}) &= -\sum_{i=1}^{k}\tilde{p}_{i}\log_{2}\tilde{p}_{i}, &
    H_{1}(\bm{x}) &= -\sum_{i=1}^{k}\tilde{q}_{i}\log_{2}\tilde{q}_{i}.
\end{aligned}
\label{eq:topk}
\end{equation}
The score is then obtained as in Eq.~(5) with these truncated entropies, and we use this form throughout the paper.
Both entropies are thus computed on supports of exactly $k$ classes, and the score measures how the probability mass is redistributed among the top-ranked classes as the support shifts by one position after the removal.

The truncated score admits an exact decomposition. 
Let $m=\tilde{p}_1$ be the share of the predicted class within the top-$k$ candidates, $\alpha=\tilde{q}_k$ the share of the $(k{+}1)$-th class that enters the candidate set after the removal, and $\boldsymbol{\pi}$ the distribution over the classes ranked from second to $k$-th, renormalized to sum to one. 
With the binary entropy $h(x)=-x\log_2 x-(1-x)\log_2(1-x)$, the chain rule of entropy gives $H_0=h(m)+(1-m)H(\boldsymbol{\pi})$ and $H_1=h(\alpha)+(1-\alpha)H(\boldsymbol{\pi})$, and therefore
\begin{equation*}
S=(m-\alpha)\,H(\boldsymbol{\pi})-\bigl[h(m)-h(\alpha)\bigr],
\end{equation*}
which is an identity rather than an approximation, with $m\ge 1/k\ge\alpha$. Since $\tilde{\boldsymbol{q}}$ is the distribution over the top-ranked candidates conditioned on the event that the predicted class is not the answer, $H_1$ is the uncertainty among the candidates under the hypothesis that the prediction is wrong, and $S$ measures how much the uncertainty changes under this hypothesis. 
Details are provided in the supplementary material.

The size of the candidate set controls how locally the collapse is measured, as it determines which classes the score treats as genuine competitors of the prediction. We set it to the extent of the model's confusion on ID data rather than tuning it for detection performance.

\subsubsection{Determining the Candidate Set Size.}
Since the score measures how the distribution changes once the predicted class is removed, the candidate set should be wide enough to cover the range over which the model actually remains uncertain, yet no wider.
We therefore determine $k$ from how far the true class is typically pushed down the ranking when the model errs on ID data.
On ID training images, which are disjoint from the data used for evaluation, we perform zero-shot classification with the frozen model and collect the samples it misclassifies, denoted by $X_{\mathrm{tr}}^{\times}$. 
We record the rank $r(\bm{x})$ of the ground-truth class in the sorted probability vector for each of them, and we take as $k$ the smallest candidate size that covers a fraction $\rho$ of these errors,
\begin{equation}
    k(\rho)=\min\Big\{k\in\mathbb{N} \ \big|\ \frac{1}{|X_{\mathrm{tr}}^{\times}|}\sum_{\bm{x}\in X_{\mathrm{tr}}^{\times}}\ind\big[r(\bm{x})\leq k\big]\geq\rho\Big\}.
\label{eq:k_define}
\end{equation}
The candidate set is thereby chosen to cover the range within which the model still keeps the correct class in contention when it fails, and since it is estimated from ID training data alone and then held fixed, the score remains post-hoc and uses no information from the test distribution.
This step uses the labels only to read the rank of the true class from the outputs of the frozen model, and no model parameter is updated.
For ImageNet-1k we use a random subset of 50{,}000 training images (3.9\% of the training set), and the same $k$ is obtained from 10{,}000 images (0.78\% of the training set) onward, as shown in the supplementary material.

%% file: sec/4_experiment.tex
\begin{table*}[t!]
\centering
\small
\setlength{\tabcolsep}{0.7mm}
\begin{tabular}{@{}lccccccccccccccc@{}}
\toprule
& \multicolumn{15}{c}{\textbf{Failure Detection} (ID: ImageNet-1k \;/\; OOD source below)} \\
\cmidrule(lr){2-16}
\multirow{2}{*}{Methods}
& \multicolumn{3}{c}{iNaturalist} & \multicolumn{3}{c}{SUN}
& \multicolumn{3}{c}{Places} & \multicolumn{3}{c}{Texture}
& \multicolumn{3}{c}{Average} \\
\cmidrule(lr){2-4} \cmidrule(lr){5-7} \cmidrule(lr){8-10} \cmidrule(lr){11-13} \cmidrule(lr){14-16}
& FPR$\downarrow$ & AURC$\downarrow$ & ROC$\uparrow$
& FPR$\downarrow$ & AURC$\downarrow$ & ROC$\uparrow$
& FPR$\downarrow$ & AURC$\downarrow$ & ROC$\uparrow$
& FPR$\downarrow$ & AURC$\downarrow$ & ROC$\uparrow$
& FPR$\downarrow$ & AURC$\downarrow$ & ROC$\uparrow$ \\
\midrule
& \multicolumn{15}{c}{\textit{ViT-B/16}} \\
\midrule
MCM            & 71.15 & 168.32 & 83.58 & 72.34 & 171.48 & 82.74 & 72.06 & 176.25 & 81.69 & 73.47 & 106.35 & 80.22 & 72.25 & 155.60 & 82.06 \\
SeTAR+MCM      & 72.39 & 171.72 & 83.14 & 73.25 & 175.10 & 82.45 & 73.11 & 178.17 & 81.50 & 72.39 & 106.53 & 80.32 & 72.78 & 157.88 & 81.85 \\
GL-MCM         & 72.03 & 171.53 & 83.51 & 72.75 & 175.86 & 82.46 & 73.24 & 180.98 & 81.36 & 73.54 & 110.79 & 79.47 & 72.89 & 159.79 & 81.70 \\
SeTAR+GL-MCM   & 74.34 & 177.35 & 82.59 & 75.34 & 183.71 & 81.19 & 75.48 & 188.01 & 80.05 & 76.37 & 116.82 & 78.00 & 75.38 & 166.47 & 80.46 \\
Entropy        & 87.73 & 295.02 & 59.63 & 85.87 & 255.06 & 67.59 & 87.47 & 269.40 & 65.19 & 86.92 & 175.55 & 63.28 & 87.00 & 248.76 & 63.92 \\
GEN$^\dagger$  & 91.51 & 278.60 & 66.78 & 91.49 & 275.11 & 67.86 & 91.48 & 282.97 & 66.11 & 92.09 & 201.62 & 60.30 & 91.64 & 259.57 & 65.26 \\
RankFeat$^\dagger$ & 92.12 & 308.10 & 59.83 & 96.28 & 395.49 & 47.73 & 95.24 & 376.02 & 50.13 & 94.65 & 236.40 & 53.25 & 94.57 & 329.00 & 52.73 \\
TrustVLM-D$^\ddagger$ & 72.56 & 185.79 & 79.17 & 75.28 & 206.26 & 74.61 & 77.98 & 216.98 & 72.91 & 73.94 & 113.00 & 78.03 & 74.94 & 180.51 & 76.18 \\
SIRC           & 88.59 & 317.70 & 53.95 & 88.84 & 303.18 & 57.16 & 88.11 & 288.69 & 60.15 & 88.35 & 182.64 & 61.52 & 88.47 & 273.05 & 58.20 \\
LogitGap       & 68.68 & 162.08 & 84.58 & 69.99 & 167.36 & 83.32 & 70.15 & 171.54 & 82.37 & 71.02 & 102.41 & 81.20 & 69.96 & 150.85 & 82.87 \\
MCM + TAG      & 75.76 & 182.98 & 80.95 & 75.78 & 181.95 & 81.21 & 76.18 & 186.98 & 80.19 & 76.04 & 112.37 & 79.03 & 75.94 & 166.07 & 80.35 \\
CoVer          & 70.87 & 175.18 & 83.41 & 71.49 & 176.36 & 83.07 & 71.76 & 181.25 & 81.98 & 72.79 & 109.56 & 80.59 & 71.73 & 160.59 & 82.26 \\
CMA            & 72.72 & 171.69 & 83.62 & 73.41 & 175.87 & 82.39 & 73.19 & 179.35 & 81.58 & 74.62 & 109.23 & 79.84 & 73.49 & 159.03 & 81.86 \\
MoD            & 73.12 & 174.77 & 82.53 & 73.80 & 185.67 & 79.64 & 73.17 & 180.94 & 80.82 & 73.54 & 103.73 & 81.65 & 73.41 & 161.28 & 81.16 \\
\rowcolor{gray!10}
\textbf{CoRE (Ours)}  & \textbf{60.73} & \textbf{150.00} & \textbf{85.85} & \textbf{63.40} & \textbf{157.07} & \textbf{84.49} & \textbf{63.87} & \textbf{161.22} & \textbf{83.51} & \textbf{67.35} & \textbf{95.13} & \textbf{82.71} & \textbf{63.84} & \textbf{140.86} & \textbf{84.14} \\
\midrule
& \multicolumn{15}{c}{\textit{ViT-B/32}} \\
\midrule
MCM            & 72.22 & 182.81 & 83.39 & 72.23 & 185.67 & 82.70 & 71.98 & 187.95 & 82.02 & 74.54 & 116.69 & 79.85 & 72.74 & 168.28 & 81.99 \\
SeTAR+MCM      & 71.40 & 182.55 & 83.34 & 72.30 & 186.02 & 82.62 & 71.87 & 188.11 & 81.93 & 73.62 & 115.45 & 80.10 & 72.30 & 168.03 & 82.00 \\
GL-MCM         & 70.89 & 181.65 & 83.47 & 72.12 & 185.80 & 82.74 & 72.22 & 188.70 & 81.95 & 72.63 & 118.06 & 79.35 & 71.97 & 168.55 & 81.88 \\
SeTAR+GL-MCM   & 72.44 & 186.93 & 82.63 & 72.61 & 189.82 & 82.09 & 72.43 & 192.21 & 81.29 & 75.74 & 126.65 & 77.27 & 73.30 & 173.90 & 80.82 \\
Entropy        & 88.01 & 286.53 & 65.72 & 88.32 & 277.93 & 68.17 & 88.56 & 288.13 & 65.92 & 89.71 & 200.10 & 62.13 & 88.65 & 263.17 & 65.48 \\
GEN$^\dagger$  & 92.40 & 297.74 & 67.03 & 92.55 & 294.59 & 68.39 & 92.68 & 301.56 & 66.74 & 93.25 & 221.96 & 59.70 & 92.72 & 278.96 & 65.47 \\
RankFeat$^\dagger$ & 97.64 & 467.84 & 40.03 & 96.59 & 420.24 & 46.81 & 94.71 & 374.10 & 53.00 & 99.03 & 351.14 & 39.98 & 96.99 & 403.33 & 44.95 \\
TrustVLM-D$^\ddagger$ & 70.37 & 193.50 & 79.61 & 73.75 & 214.48 & 75.11 & 76.47 & 224.96 & 73.63 & 71.90 & 116.06 & 79.14 & 73.12 & 187.25 & 76.87 \\
SIRC           & 89.27 & 332.10 & 55.04 & 89.10 & 312.02 & 59.35 & 89.38 & 307.29 & 60.66 & 89.32 & 202.35 & 60.31 & 89.27 & 288.44 & 58.84 \\
LogitGap       & 69.32 & 176.21 & 84.30 & 69.54 & 180.55 & 83.24 & 69.64 & 182.71 & 82.66 & 71.74 & 111.28 & 80.99 & 70.06 & 162.69 & 82.80 \\
MCM + TAG      & 75.19 & 191.73 & 81.87 & 74.59 & 191.76 & 81.82 & 74.87 & 195.14 & 81.01 & 76.60 & 122.11 & 78.88 & 75.31 & 175.19 & 80.90 \\
CoVer          & 69.40 & 187.65 & 83.19 & 70.22 & 191.28 & 82.61 & 70.98 & 196.28 & 81.52 & 70.41 & 116.40 & 80.93 & 70.25 & 172.90 & 82.06 \\
CMA            & 73.37 & 186.59 & 83.30 & 73.65 & 190.60 & 82.33 & 72.72 & 191.63 & 81.87 & 76.03 & 121.10 & 79.12 & 73.94 & 172.48 & 81.65 \\
MoD            & 72.33 & 183.64 & 83.66 & 72.87 & 188.83 & 82.27 & 72.85 & 190.96 & 81.70 & 72.85 & 113.61 & 81.05 & 72.73 & 169.26 & 82.17 \\
\rowcolor{gray!10}
\textbf{CoRE (Ours)}  & \textbf{62.40} & \textbf{165.86} & \textbf{85.18} & \textbf{64.43} & \textbf{172.39} & \textbf{83.85} & \textbf{64.95} & \textbf{174.94} & \textbf{83.25} & \textbf{67.39} & \textbf{104.45} & \textbf{82.25} & \textbf{64.79} & \textbf{154.41} & \textbf{83.63} \\
\bottomrule
\end{tabular}%
\caption{Failure detection results by using ImageNet-1k as the ID dataset with ViT-B/16 and ViT-B/32 CLIP encoders. ROC denotes AUROC, $\dagger$ denotes methods designed for supervised classifiers and adapted to CLIP, and $\ddagger$ denotes the 1-shot setting. Best results are in \textbf{bold}.}
\label{tab:standard_fd}
\end{table*}

\begin{table}[t!]
\centering
\small
\setlength{\tabcolsep}{0.7mm}
\begin{tabular}{lcccccc}
\toprule
& \multicolumn{6}{c}{\textbf{FD} (ID: ImageNet-1k, OOD: OpenOOD)} \\ 
\cmidrule(lr){2-7}
\multirow{2}{*}{Methods}
& \multicolumn{3}{c}{Near-OOD} & \multicolumn{3}{c}{Far-OOD} \\
\cmidrule(lr){2-4} \cmidrule(lr){5-7}
& FPR$\downarrow$ & AURC$\downarrow$ & ROC$\uparrow$
& FPR$\downarrow$ & AURC$\downarrow$ & ROC$\uparrow$ \\
\midrule
& \multicolumn{6}{c}{\textit{ViT-B/16}} \\
\midrule
MCM            & 78.40 & 240.77 & 72.68 & 71.52 & 186.02 & 82.22 \\
SeTAR+MCM      & 79.88 & 244.64 & 72.31 & 72.33 & 188.79 & 82.05 \\
GL-MCM         & 77.89 & 240.30 & 73.14 & 72.59 & 191.93 & 81.74 \\
SeTAR+GL-MCM   & 79.54 & 244.72 & 72.07 & 74.76 & 197.74 & 80.62 \\
Entropy        & 93.86 & 382.39 & 49.75 & 88.15 & 305.90 & 60.52 \\
GEN$^\dagger$  & 94.41 & 385.09 & 49.78 & 91.92 & 307.39 & 63.24 \\
RankFeat$^\dagger$ & 96.90 & 433.02 & 45.78 & 93.74 & 348.78 & 55.41 \\
TrustVLM-D$^\ddagger$ & 81.60 & 261.28 & 69.42 & 73.24 & 202.47 & 78.62 \\
SIRC           & 90.75 & 335.16 & 56.06 & 88.29 & 304.45 & 59.77 \\
LogitGap       & 76.57 & 229.43 & 74.87 & 69.23 & 179.74 & 83.29 \\
MCM + TAG      & 81.85 & 256.77 & 69.57 & 75.54 & 199.33 & 80.00 \\
CoVer          & 78.20 & 255.71 & 72.79 & 71.04 & 197.02 & 82.28 \\
CMA            & 79.18 & 242.52 & 72.89 & 72.98 & 190.04 & 81.99 \\
MoD            & 75.59 & 218.12 & 76.56 & 73.57 & 190.08 & 82.09 \\
\rowcolor{gray!10}
\textbf{CoRE (Ours)}  & \textbf{71.51} & \textbf{214.13} & \textbf{77.50} & \textbf{62.67} & \textbf{167.65} & \textbf{84.75} \\
\midrule
& \multicolumn{6}{c}{\textit{ViT-B/32}} \\
\midrule
MCM            & 78.36 & 271.22 & 73.06 & 71.88 & 204.32 & 82.28 \\
SeTAR+MCM      & 78.00 & 269.19 & 73.25 & 71.40 & 204.37 & 82.18 \\
GL-MCM         & 77.10 & 266.56 & 73.49 & 71.15 & 205.92 & 81.89 \\
SeTAR+GL-MCM   & 78.27 & 270.12 & 72.79 & 73.07 & 212.63 & 80.49 \\
Entropy        & 94.04 & 410.79 & 51.60 & 88.99 & 316.77 & 63.42 \\
GEN$^\dagger$  & 94.58 & 417.19 & 50.87 & 92.92 & 334.28 & 63.10 \\
RankFeat$^\dagger$ & 96.67 & 467.68 & 43.94 & 97.54 & 468.68 & 42.24 \\
TrustVLM-D$^\ddagger$ & 80.44 & 283.82 & 70.57 & 70.80 & 212.58 & 79.51 \\
SIRC           & 92.10 & 388.32 & 53.90 & 89.59 & 333.07 & 59.11 \\
LogitGap       & 76.14 & 260.22 & 75.06 & 69.38 & 196.86 & 83.40 \\
MCM + TAG      & 81.53 & 287.07 & 70.27 & 74.65 & 213.01 & 80.94 \\
CoVer          & 77.44 & 286.01 & 72.83 & 69.27 & 209.79 & 82.15 \\
CMA            & 79.15 & 273.49 & 73.00 & 73.14 & 209.27 & 81.85 \\
MoD            & 76.50 & 259.42 & 74.78 & 71.96 & 205.83 & 82.42 \\
\rowcolor{gray!10}
\textbf{CoRE (Ours)}  & \textbf{72.09} & \textbf{245.03} & \textbf{77.66} & \textbf{62.74} & \textbf{185.69} & \textbf{84.57} \\
\bottomrule
\end{tabular}%
\caption{Failure detection results on the OpenOOD benchmark with ViT-B/16 and ViT-B/32 CLIP encoders. ROC denotes AUROC, $\dagger$ denotes methods designed for supervised classifiers and adapted to CLIP, and $\ddagger$ denotes the 1-shot setting. Full results are available in the supplementary material.}
\label{tab:openood_fd}
\end{table}

\section{Experiments}
\subsection{Experimental Settings}

\subsubsection{Dataset.}
We adopt ImageNet-1k~\cite{imagenet1k} as the ID dataset. Following the protocol established in ~\cite{mos}, we use iNaturalist~\cite{inaturalist}, SUN~\cite{sun}, Places~\cite{places}, and Texture~\cite{textures} as OOD test sets. We additionally evaluate under the OpenOOD benchmark~\cite{openood, openoodv15}, which comprises SSB-hard~\cite{ssbhard} and NINCO~\cite{ninco} as near-OOD datasets, and iNaturalist~\cite{inaturalist}, Texture~\cite{textures}, and OpenImage-O~\cite{openimageo} as far-OOD datasets.

\subsubsection{Baselines.}
We compare our method against baselines from four categories: 
(1) Zero-shot, training-free VLM-based methods, including MCM~\cite{mcm}, GL-MCM~\cite{glmcm}, SeTAR~\cite{setar}, CMA~\cite{cma}, MoD (Mysteries of the Deep)~\cite{mod}, CoVer~\cite{cover}, LogitGap~\cite{logitgap} and TAG~\cite{tag}. 
(2) Post-hoc OOD detection methods include Entropy, GEN~\cite{gen}, and RankFeat~\cite{rankfeat}, where GEN and RankFeat are originally designed for supervised classifiers and adapted to the frozen CLIP outputs in our setting.
For RankFeat~\cite{rankfeat}, we faithfully port the official ViT implementation to CLIP by removing the rank-1 component from the output of the penultimate transformer block of the vision encoder and apply the energy score to the resulting image-text similarities, and we detail the porting procedure in the supplementary material.
For GEN~\cite{gen}, the original score orientation is inverted on the nearly uniform softmax at $\tau = 1$, with an average AUROC of about 35 on the standard benchmark, so we report its sign-flipped version in the main experiments, which is the more favorable orientation for this baseline on the benchmark.
(3) Misclassification detection methods, for which we include TrustVLM~\cite{trustvlm} in its TrustVLM-D variant under the 1-shot setting, which outperforms TrustVLM-C.
Other recent misclassification detection approaches could not be included for reproducibility reasons: FSMisD~\cite{fsmisd} and ICPE~\cite{icpe} do not provide public code; ORCA~\cite{orca} releases dataset-specific code (EuroSAT~\cite{eurosat} only); and ViLU~\cite{vilu} and LMN~\cite{lmn} require training, which is incompatible with our training-free setting. 
(4) Post-hoc failure detection methods, for which we include SIRC~\cite{scodsirc} with the ($-H$, Residual) variant reported by the original paper as the most consistent over the baseline.

\subsubsection{Implementation Details.}
We employ CLIP~\cite{clip} with ViT-B/16 and ViT-B/32 backbones and follow the official implementations of the baselines, using a unified temperature of \(\tau=1\) following MCM~\cite{mcm}.
Main results are reported from a single run with fixed random seeds, and their robustness across five subsampling seeds is verified in Sec.~\ref{sec:seed}. Further implementation details are provided in the supplementary material.

\subsubsection{Evaluation Metrics.}
\label{sec:eval_metric}
Following the failure detection protocol of RCL~\cite{rcl}, we regard both misclassified ID samples and OOD samples as failures to be detected, and keep their numbers equal by randomly sampling a subset of the larger set.
We evaluate failure detection performance with three standard metrics: 
(1) FPR95, the fraction of correctly classified ID samples that are rejected at the threshold where 95\% of failure samples are rejected.
(2) AUROC(ROC), the area under the receiver operating characteristic curve, which measures the separability between correct predictions and failures in a threshold-independent manner.
(3) AURC, the area under the risk–coverage curve, which measures the expected error rate (risk) over all confidence thresholds as the model selectively accepts predictions with higher confidence. 
FPR95 and AUROC are reported as percentages, and AURC values are scaled by $10^3$.

\subsection{Main Results}
Tables~\ref{tab:standard_fd} and \ref{tab:openood_fd} show that CoRE consistently outperforms all compared baselines on the standard benchmark and across the near- and far-OOD group averages of OpenOOD under the unified temperature protocol, with ImageNet-1k as the ID dataset.
The improvements hold across all three metrics and both CLIP backbones, demonstrating the effectiveness of CoRE across different OOD sources and encoders.

%% file: sec/5_ablation_and_analyses.tex
\subsection{Ablation Study and Analyses}
\paragraph{Effect of Each Entropy Term.}
Table~\ref{tab:ablation} shows the effect of each entropy term in the proposed score, where all variants are computed on the same truncated top-$k$ distribution with $k$ fixed as in Sec.~\ref{sec:method_topk_dist}. 
Both single-term variants perform poorly on every benchmark and backbone, showing that neither the sharpness of the top-$k$ distribution nor the structure of the residual distribution is discriminative on its own. 
The failure signal emerges when the two entropies are compared, revealing how strongly the probability mass is redistributed among the top-$k$ candidate classes once the predicted class is removed.
Eq.~(6) also admits the $(k{+}1)$-th class when the predicted class is removed.
A removal-only variant that omits it stays within 0.21 AUROC of CoRE on the standard benchmark with both backbones, showing that the failure signal originates from the removal itself and that admitting the $(k{+}1)$-th class is a normalization choice rather than a source of performance, as detailed in the supplementary material.

\paragraph{Generalization to Other Backbones and ID Datasets.}
CoRE generalizes to CLIP ViT-L/14, achieving the best performance across all datasets and metrics of the standard benchmark while retaining $k=35$ without re-estimation. On Stanford Cars, with $k=12$ determined by Eq.~(\ref{eq:k_define}), CoRE achieves the lowest FPR95 and AURC on both backbones, whereas LogitGap attains a higher AUROC. Full results are provided in the supplementary material.

\begin{table}[t]
\centering
\small
\setlength{\tabcolsep}{1.2mm}
\begin{tabular}{lcccccc}
\toprule
& \multicolumn{3}{c}{ViT-B/16} & \multicolumn{3}{c}{ViT-B/32} \\
\cmidrule(lr){2-4}\cmidrule(lr){5-7}
Metric & $-H_0$ & $-H_1$ & Ours & $-H_0$ & $-H_1$ & Ours \\
\midrule
\multicolumn{7}{c}{\textit{Standard OOD}} \\
FPR$\downarrow$ & 87.59 & 92.29 & \textbf{63.84} & 85.70 & 91.09 & \textbf{64.79} \\
AURC$\downarrow$ & 201.73 & 252.91 & \textbf{140.86} & 208.78 & 258.39 & \textbf{154.41} \\
AUROC$\uparrow$ & 77.02 & 67.73 & \textbf{84.14} & 77.61 & 68.84 & \textbf{83.63} \\
\midrule
\multicolumn{7}{c}{\textit{OpenOOD (Near)}} \\
FPR$\downarrow$ & 91.32 & 94.49 & \textbf{71.51} & 90.46 & 94.10 & \textbf{72.09} \\
AURC$\downarrow$ & 303.49 & 366.89 & \textbf{214.13} & 329.79 & 392.28 & \textbf{245.03} \\
AUROC$\uparrow$ & 66.00 & 54.92 & \textbf{77.50} & 67.00 & 56.26 & \textbf{77.66} \\
\midrule
\multicolumn{7}{c}{\textit{OpenOOD (Far)}} \\
FPR$\downarrow$ & 89.10 & 93.12 & \textbf{62.67} & 87.55 & 92.19 & \textbf{62.74} \\
AURC$\downarrow$ & 262.06 & 319.44 & \textbf{167.65} & 279.60 & 335.79 & \textbf{185.69} \\
AUROC$\uparrow$ & 72.88 & 62.97 & \textbf{84.75} & 73.83 & 64.32 & \textbf{84.57} \\
\bottomrule
\end{tabular}
\caption{Ablation study on each entropy term with frozen CLIP ViT-B/16 and ViT-B/32 on ImageNet-1k (ID). Ours denotes $H_1-H_0$, each variant is oriented so that a larger value indicates a more reliable prediction, and all variants use the same truncated distribution with $k$ fixed as in Sec.~\ref{sec:method_topk_dist}.}
\label{tab:ablation}
\end{table}

\paragraph{Choice of k and Robustness under Different k.}
Following Eq.~(7), we measure on the misclassified ID training samples how far the ground-truth class is pushed down the ranking, and find that it stays within the top 3, 17, and 35 classes for 50\%, 90\%, and 95\% of the errors, respectively.
Beyond this point the rank grows steeply, reaching 161 at 99\%, and such errors are extreme failures in which the correct class has dropped out of contention altogether rather than competing locally with the prediction, so we set $\rho=0.95$ and fix the resulting $k=35$ in all ImageNet-1k experiments.
Sweeping $k$ in the supplementary material shows that, on the standard benchmark with ViT-B/16, the failure detection AUROC remains stable across a broad range of $k$, dropping noticeably only at very small values, indicating that CoRE does not depend on a finely tuned $k$.

\paragraph{Effect of Temperature Scaling.}
\label{sec:temp_scale}
CoRE is robust across $\tau \in [0.1, 10]$ but degrades at $\tau=0.01$, where softmax saturation weakens the residual structure that CoRE measures. We fix $\tau=1$ for all methods following MCM~\cite{mcm}. Detailed results are provided in the supplementary material.

%% file: sec/6_conclusion.tex
\section{Conclusion}
We studied failure detection with frozen vision-language models, where only correctly classified ID predictions should be accepted while misclassified ID and OOD inputs must be rejected alike. 
We characterized the single case that should be accepted, observing that a correct prediction is distinguished by the absence of any comparable alternative behind the predicted class, and turned the observation into a post-hoc score given by the entropy change induced by removing the predicted class, measured over the top-ranked classes that actually compete for the prediction.
Requiring a single forward pass and no additional model training or auxiliary samples at inference, the score improves failure detection on the standard and OpenOOD benchmarks with two CLIP backbones.

%% file: sec/X_suppl.tex
\clearpage
\maketitlesupplementary

\section{Implementation Details}
All experiments are conducted on a single NVIDIA GeForce RTX 3090 GPU (24GB) running Ubuntu 20.04.6, with Python 3.11, PyTorch 2.6.0, and CUDA 12.4, using the official CLIP checkpoints. The random seed is fixed to 42 for the balanced subsampling of misclassified ID and OOD samples described in the evaluation protocol, and the main results are obtained from a single run. We use the CLIP checkpoints released by OpenAI, accessed through the HuggingFace transformers implementation of CLIP, namely
\texttt{openai/clip-vit-base-patch16} and \texttt{openai/clip-vit-base-patch32}. 

Two sources of randomness exist in our pipeline and both are fixed. 
The balanced subsampling of misclassified ID and OOD samples in the evaluation protocol uses random seed 42, as stated in the main paper.
The estimation of the candidate set size $k$ streams a subset of ImageNet-1k training images with a separate random seed of 0, which is the only place where the ID training data is accessed. 
Given the frozen model and these two seeds, the main experimental results are deterministic under this configuration. 
We additionally verified that streaming with a different seed of 42 returns the identical k=35 from the same 50{,}000-image budget, so the choice of the streaming seed does not affect any experimental configuration.

\section{Full Results on the OpenOOD Benchmark}
Table~\ref{tab:supp_openood_far} and Table~\ref{tab:supp_openood_near} provide the complete per-dataset failure detection results on the OpenOOD benchmark~\cite{openood, openoodv15}, whose group averages are reported in Table~3 of the main paper. The near-OOD group consists of SSB-hard~\cite{ssbhard} and NINCO~\cite{ninco}, and the far-OOD group consists of iNaturalist~\cite{inaturalist}, Texture~\cite{textures}, and OpenImage-O~\cite{openimageo}, with ImageNet-1k~\cite{imagenet1k} as the ID dataset and the same evaluation protocol as the main paper.
 
On the far-OOD group, CoRE achieves the best result on every dataset, every metric, and both backbones. 
The margin over the strongest baseline is largest on iNaturalist and OpenImage-O, where CoRE reduces the FPR95 by 7.45 and 7.73 over LogitGap on ViT-B/16 and by 7.17 and 7.01 on ViT-B/32, indicating that the collapse signal remains discriminative when the OOD samples are semantically distant from the label space.

On the near-OOD group, CoRE achieves the best average on both backbones and the best result on NINCO for every metric, where it reduces the FPR95 by 6.96 on ViT-B/16 and by 5.75 on ViT-B/32 over the strongest baseline. 
SSB-hard on ViT-B/16 is the only setting where a baseline surpasses CoRE, as MoD (Mysteries of the Deep)~\cite{mod} obtains a lower FPR95 by 1.20 and a higher AUROC by 0.90, while CoRE remains the second best on this dataset and recovers the best result on SSB-hard with ViT-B/32. 
The advantage of Mysteries of the Deep, which aggregates scores from multiple intermediate layers, is thus confined to a single dataset and a single backbone, whereas CoRE attains the best group average on both backbones with a single training-free score computed from the output distribution alone.

\begin{table*}[t]
\centering
\small
\setlength{\tabcolsep}{3.2pt}
\begin{tabular}{lcccccccccccc}
\toprule
& \multicolumn{12}{c}{\textbf{Failure Detection} (ID: ImageNet-1k, OOD: OpenOOD(Far-OOD))} \\
\cmidrule(lr){2-13}
Methods & \multicolumn{3}{c}{iNaturalist} & \multicolumn{3}{c}{Texture} & \multicolumn{3}{c}{OpenImage-O} & \multicolumn{3}{c}{Average} \\
\cmidrule(lr){2-4} \cmidrule(lr){5-7} \cmidrule(lr){8-10} \cmidrule(lr){11-13}
& FPR$\downarrow$ & AURC$\downarrow$ & AUROC$\uparrow$
& FPR$\downarrow$ & AURC$\downarrow$ & AUROC$\uparrow$
& FPR$\downarrow$ & AURC$\downarrow$ & AUROC$\uparrow$
& FPR$\downarrow$ & AURC$\downarrow$ & AUROC$\uparrow$ \\
\midrule
& \multicolumn{12}{c}{\textit{ViT-B/16}} \\
\midrule
MCM                  & 70.54 & 185.31 & 83.56 & 72.32 & 106.88 & 80.53 & 71.71 & 265.88 & 82.56 & 71.52 & 186.02 & 82.22 \\
SeTAR+MCM            & 72.12 & 189.46 & 83.12 & 72.34 & 106.75 & 80.84 & 72.51 & 270.16 & 82.18 & 72.33 & 188.79 & 82.05 \\
GL-MCM               & 71.60 & 188.95 & 83.49 & 74.16 & 113.22 & 79.50 & 72.02 & 273.62 & 82.24 & 72.59 & 191.93 & 81.74 \\
SeTAR+GL-MCM         & 73.95 & 195.13 & 82.63 & 75.85 & 117.57 & 78.34 & 74.49 & 280.53 & 80.89 & 74.76 & 197.74 & 80.62 \\
Entropy              & 88.15 & 319.07 & 59.62 & 87.18 & 177.75 & 63.63 & 89.10 & 420.87 & 58.32 & 88.15 & 305.90 & 60.52 \\
GEN$^\dagger$        & 91.50 & 300.28 & 66.86 & 92.01 & 204.29 & 60.46 & 92.23 & 417.60 & 62.39 & 91.92 & 307.39 & 63.24 \\
RankFeat$^\dagger$   & 92.38 & 331.51 & 59.95 & 94.39 & 239.14 & 53.22 & 94.45 & 475.67 & 53.07 & 93.74 & 348.78 & 55.41 \\ 
TrustVLM-D$^\ddagger$ & 72.33 & 203.08 & 79.26 & 73.90 & 113.19 & 78.60 & 73.50 & 291.13 & 78.00 & 73.24 & 202.47 & 78.62 \\
SIRC                 & 88.58 & 339.79 & 54.17 & 88.00 & 181.98 & 62.16 & 88.30 & 391.58 & 62.99 & 88.29 & 304.45 & 59.77 \\
LogitGap             & 68.09 & 178.77 & 84.56 & 70.73 & 103.04 & 81.52 & 68.86 & 257.41 & 83.78 & 69.23 & 179.74 & 83.29 \\
MCM + TAG            & 75.08 & 203.00 & 80.29 & 75.72 & 113.17 & 79.32 & 75.81 & 281.82 & 80.39 & 75.54 & 199.33 & 80.00 \\
CoVer                & 70.93 & 193.12 & 83.28 & 71.15 & 107.59 & 81.42 & 71.05 & 290.36 & 82.14 & 71.04 & 197.02 & 82.28 \\
CMA                  & 72.39 & 188.68 & 83.60 & 73.45 & 110.07 & 80.06 & 73.09 & 271.38 & 82.32 & 72.98 & 190.04 & 81.99 \\
MoD                  & 73.33 & 193.55 & 82.38 & 73.88 & 105.53 & 81.63 & 73.50 & 271.17 & 82.28 & 73.57 & 190.08 & 82.09 \\
CoRE (Ours)          & \textbf{60.64} & \textbf{166.54} & \textbf{85.78} & \textbf{66.23} & \textbf{94.81} & \textbf{83.23} & \textbf{61.13} & \textbf{241.60} & \textbf{85.25} & \textbf{62.67} & \textbf{167.65} & \textbf{84.75} \\
\midrule
& \multicolumn{12}{c}{\textit{ViT-B/32}} \\
\midrule
MCM                  & 71.77 & 200.66 & 83.41 & 72.24 & 113.53 & 80.93 & 71.65 & 298.78 & 82.50 & 71.88 & 204.32 & 82.28 \\
SeTAR+MCM            & 71.51 & 201.08 & 83.26 & 71.19 & 112.86 & 80.87 & 71.51 & 299.16 & 82.41 & 71.40 & 204.37 & 82.18 \\
GL-MCM               & 70.72 & 200.11 & 83.49 & 71.41 & 116.54 & 80.09 & 71.32 & 301.11 & 82.10 & 71.15 & 205.92 & 81.89 \\
SeTAR+GL-MCM         & 72.22 & 205.02 & 82.61 & 74.23 & 124.29 & 77.95 & 72.75 & 308.56 & 80.92 & 73.07 & 212.63 & 80.49 \\
Entropy              & 88.23 & 309.82 & 65.59 & 89.22 & 199.50 & 62.65 & 89.52 & 441.00 & 62.01 & 88.99 & 316.77 & 63.42 \\
GEN$^\dagger$        & 92.51 & 322.49 & 66.79 & 93.10 & 223.11 & 59.89 & 93.14 & 457.23 & 62.62 & 92.92 & 334.28 & 63.10 \\
RankFeat$^\dagger$   & 97.72 & 496.98 & 39.61 & 99.08 & 356.96 & 39.80 & 95.83 & 552.10 & 47.33 & 97.54 & 468.68 & 42.24 \\
TrustVLM-D$^\ddagger$ & 70.45 & 211.73 & 79.70 & 70.72 & 115.07 & 79.77 & 71.22 & 310.94 & 79.06 & 70.80 & 212.58 & 79.51 \\
SIRC                 & 89.92 & 364.80 & 53.61 & 89.58 & 202.99 & 60.85 & 89.28 & 431.42 & 62.85 & 89.59 & 333.07 & 59.11 \\
LogitGap             & 68.74 & 193.38 & 84.36 & 70.45 & 108.14 & 82.10 & 68.94 & 289.08 & 83.74 & 69.38 & 196.86 & 83.40 \\
MCM + TAG            & 74.75 & 210.86 & 81.68 & 74.69 & 118.71 & 80.05 & 74.50 & 309.46 & 81.09 & 74.65 & 213.01 & 80.94 \\
CoVer                & 68.78 & 205.10 & 83.31 & 69.34 & 115.57 & 81.33 & 69.67 & 308.71 & 81.81 & 69.27 & 209.79 & 82.15 \\
CMA                  & 73.26 & 205.12 & 83.24 & 72.97 & 117.81 & 80.11 & 73.18 & 304.88 & 82.19 & 73.14 & 209.27 & 81.85 \\
MoD                  & 71.98 & 201.00 & 83.74 & 71.42 & 110.60 & 82.08 & 72.49 & 305.87 & 81.45 & 71.96 & 205.83 & 82.42 \\
CoRE (Ours)          & \textbf{61.57} & \textbf{182.06} & \textbf{85.31} & \textbf{64.72} & \textbf{100.43} & \textbf{83.47} & \textbf{61.93} & \textbf{274.58} & \textbf{84.93} & \textbf{62.74} & \textbf{185.69} & \textbf{84.57} \\
\bottomrule
\end{tabular}
\caption{Full failure detection results on the far-OOD dataset of the OpenOOD benchmark with ViT-B/16 and ViT-B/32 CLIP encoders. $\dagger$ denotes methods designed for supervised classifiers and adapted to CLIP, and $\ddagger$ denotes the 1-shot setting. Best results are in \textbf{bold}.}
\label{tab:supp_openood_far}
\end{table*}

\begin{table*}[t]
\centering
\small
\setlength{\tabcolsep}{5.5pt}
\begin{tabular}{lccccccccc}
\toprule
& \multicolumn{9}{c}{\textbf{Failure Detection} (ID: ImageNet-1k, OOD: OpenOOD(Near-OOD))} \\
\cmidrule(lr){2-10}
Methods & \multicolumn{3}{c}{SSB-hard} & \multicolumn{3}{c}{NINCO} & \multicolumn{3}{c}{Average} \\
\cmidrule(lr){2-4} \cmidrule(lr){5-7} \cmidrule(lr){8-10}
& FPR$\downarrow$ & AURC$\downarrow$ & AUROC$\uparrow$
& FPR$\downarrow$ & AURC$\downarrow$ & AUROC$\uparrow$
& FPR$\downarrow$ & AURC$\downarrow$ & AUROC$\uparrow$ \\
\midrule
& \multicolumn{9}{c}{\textit{ViT-B/16}} \\
\midrule
MCM                  & 82.24 & 342.56 & 70.11 & 74.56 & 138.99 & 75.26 & 78.40 & 240.77 & 72.68 \\
SeTAR+MCM            & 83.04 & 345.24 & 70.13 & 76.73 & 144.04 & 74.49 & 79.88 & 244.64 & 72.31 \\
GL-MCM               & 81.09 & 339.77 & 70.95 & 74.69 & 140.83 & 75.33 & 77.89 & 240.30 & 73.14 \\
SeTAR+GL-MCM         & 81.79 & 340.79 & 70.36 & 77.29 & 148.65 & 73.78 & 79.54 & 244.72 & 72.07 \\
Entropy              & 94.75 & 491.69 & 50.11 & 92.97 & 273.09 & 49.39 & 93.86 & 382.39 & 49.75 \\
GEN$^\dagger$        & 94.02 & 489.32 & 49.72 & 94.81 & 280.86 & 49.83 & 94.41 & 385.09 & 49.78 \\
RankFeat$^\dagger$   & 98.64 & 588.57 & 40.67 & 95.16 & 277.48 & 50.89 & 96.90 & 433.02 & 45.78 \\ 
TrustVLM-D$^\ddagger$ & 84.99 & 372.78 & 65.67 & 78.22 & 149.78 & 73.18 & 81.60 & 261.28 & 69.42 \\
SIRC                 & 89.03 & 421.07 & 57.85 & 92.47 & 249.26 & 54.27 & 90.75 & 335.16 & 56.06 \\
LogitGap             & 80.83 & 329.76 & 72.01 & 72.30 & 129.09 & 77.73 & 76.57 & 229.43 & 74.87 \\
MCM + TAG            & 84.41 & 357.11 & 67.65 & 79.29 & 156.43 & 71.49 & 81.85 & 256.77 & 69.57 \\
CoVer                & 81.56 & 365.58 & 70.74 & 74.85 & 145.84 & 74.83 & 78.20 & 255.71 & 72.79 \\
CMA                  & 83.48 & 346.36 & 69.78 & 74.89 & 138.69 & 76.00 & 79.18 & 242.52 & 72.89 \\
MoD                  & \textbf{76.49} & \textbf{305.29} & \textbf{75.25} & 74.69 & 130.96 & 77.88 & 75.59 & 218.12 & 76.56 \\
CoRE (Ours)          & 77.69 & 313.31 & 74.35 & \textbf{65.34} & \textbf{114.94} & \textbf{80.65} & \textbf{71.51} & \textbf{214.13} & \textbf{77.50} \\
\midrule
& \multicolumn{9}{c}{\textit{ViT-B/32}} \\
\midrule
MCM                  & 81.98 & 393.87 & 70.54 & 74.75 & 148.56 & 75.58 & 78.36 & 271.22 & 73.06 \\
SeTAR+MCM            & 81.70 & 389.71 & 70.92 & 74.30 & 148.66 & 75.59 & 78.00 & 269.19 & 73.25 \\
GL-MCM               & 80.34 & 385.38 & 71.27 & 73.85 & 147.75 & 75.72 & 77.10 & 266.56 & 73.49 \\
SeTAR+GL-MCM         & 80.96 & 387.93 & 70.68 & 75.58 & 152.31 & 74.90 & 78.27 & 270.12 & 72.79 \\
Entropy              & 94.40 & 537.23 & 51.93 & 93.68 & 284.35 & 51.28 & 94.04 & 410.79 & 51.60 \\
GEN$^\dagger$        & 94.11 & 534.99 & 51.76 & 95.04 & 299.39 & 49.98 & 94.58 & 417.19 & 50.87 \\
RankFeat$^\dagger$   & 96.71 & 596.30 & 44.27 & 96.64 & 339.06 & 43.61 & 96.67 & 467.68 & 43.94 \\
TrustVLM-D$^\ddagger$ & 84.11 & 414.60 & 66.64 & 76.78 & 153.03 & 74.50 & 80.44 & 283.82 & 70.57 \\
SIRC                 & 91.34 & 506.11 & 54.51 & 92.85 & 270.53 & 53.30 & 92.10 & 388.32 & 53.90 \\
LogitGap             & 80.76 & 383.13 & 72.02 & 71.51 & 137.30 & 78.10 & 76.14 & 260.22 & 75.06 \\
MCM + TAG            & 84.55 & 410.57 & 68.15 & 78.52 & 163.57 & 72.39 & 81.53 & 287.07 & 70.27 \\
CoVer                & 81.05 & 417.59 & 70.44 & 73.84 & 154.44 & 75.23 & 77.44 & 286.01 & 72.83 \\
CMA                  & 82.48 & 396.68 & 70.19 & 75.81 & 150.30 & 75.80 & 79.15 & 273.49 & 73.00 \\
MoD                  & 78.92 & 376.25 & 72.32 & 74.08 & 142.59 & 77.23 & 76.50 & 259.42 & 74.78 \\
CoRE (Ours)          & \textbf{78.42} & \textbf{367.86} & \textbf{74.18} & \textbf{65.76} & \textbf{122.21} & \textbf{81.15} & \textbf{72.09} & \textbf{245.03} & \textbf{77.66} \\
\bottomrule
\end{tabular}
\caption{Full failure detection results on the near-OOD dataset of the OpenOOD benchmark with ViT-B/16 and ViT-B/32 CLIP encoders. $\dagger$ denotes methods designed for supervised classifiers and adapted to CLIP, and $\ddagger$ denotes the 1-shot setting. Best results are in \textbf{bold}.}
\label{tab:supp_openood_near}
\end{table*}

\section{Candidate Set Size $k$}
Throughout the paper, $k$ is estimated from a random subset of 50,000 ImageNet-1k training images (3.9\% of the full training set), streamed with a fixed seed 0, rather than the entire training set. 
Approximately 15,900 misclassified samples are collected from this subset (68.26\% zero-shot accuracy), which is sufficient to estimate the 95th-percentile ground-truth rank stably, as we verify below. 

\subsection{Data-Efficient Selection of $k$}
\label{sec:data_efficient_k}
The candidate set size used throughout the paper is estimated from a random subset of 50{,}000 ImageNet-1k training images (3.90\% of the 1{,}281{,}167 training images), streamed with a fixed seed rather than traversing the full training set. 
A natural concern is whether this estimate, and the resulting failure detection performance, depend on how much ID training data is available. 
We therefore repeat the selection procedure of Eq.~(7) on smaller subsets of 1{,}000 to 25{,}000 images, obtained from the same streaming pipeline with the same seed, so that every run is deterministic.

Table~\ref{tab:supp_data_efficient_k} reports the selected $k$ and the resulting failure detection performance. 
The estimate converges quickly. 
From 10{,}000 images (0.78\% of the training set) onward, the procedure returns exactly the same $k=35$ as the full 50{,}000-image subset. 
With fewer images the 95th-percentile rank fluctuates moderately, with $k=26$ at 1{,}000 images and $k=38$ at 5{,}000 images, which is expected since the estimate is a tail quantile of the rank distribution. 
This fluctuation is inconsequential for detection. 
Across $k \in \{26, 35, 38\}$ the average FPR95 varies only from 62.65 to 64.26 and the average AUROC from 84.10 to 84.23,  
consistent with the robustness to $k$ shown in Sec.~\ref{sec:robust_k}. 
Even the $k$ estimated from only 1{,}000 labeled images yields performance on par with the setting used in the main paper. 
We also observe that the 99th-percentile rank keeps drifting from 192 to 161 as the subset grows while the 95th percentile is already fixed at 10{,}000 images, which further supports the choice of $\rho=0.95$ over $\rho=0.99$ in Eq.~(7), as the latter is governed by extreme failures whose ranks remain unstable. 
The selection of $k$ therefore requires only a small fraction of the ID training data, and the conclusions of the paper are unchanged across a 50-fold range of data budget.
The selection is robust to the streaming seed as well. 
Repeating the procedure with a different seed 42 returns the identical $k=35$ for every subset of 10{,}000 images or more, while the 99th-percentile rank varies substantially across seeds, which again reflects the instability of the extreme tail and supports the choice of $\rho=0.95$.

\begin{table}[t]
\centering
\begin{tabular}{rrc ccc}
\toprule
\multicolumn{2}{c}{ID training subset} & \multirow{2}{*}{$k$}
& \multicolumn{3}{c}{FD performance (avg.)} \\
\cmidrule(lr){1-2} \cmidrule(lr){4-6}
\#images & \% of full & & FPR95$\downarrow$ & AUROC$\uparrow$ & AURC$\downarrow$ \\
\midrule
1{,}000  & 0.08 & 26 & 62.65 & 84.23 & 139.65 \\
5{,}000  & 0.39 & 38 & 64.26 & 84.10 & 141.23 \\
10{,}000 & 0.78 & 35 & 63.84 & 84.14 & 140.86 \\
25{,}000 & 1.95 & 35 & 63.84 & 84.14 & 140.86 \\
50{,}000 & 3.90 & 35 & 63.84 & 84.14 & 140.86 \\
\bottomrule
\end{tabular}
\caption{Data efficiency of the candidate set size selection (Eq.~(7), $\rho=0.95$). $k$ is estimated from random subsets of the ImageNet-1k training set of varying size, and failure detection performance is reported on the standard benchmark (ID: ImageNet-1k) with CLIP ViT-B/16, averaged over the four OOD datasets.}
\label{tab:supp_data_efficient_k}
\end{table} 

\begin{table*}[t]
\centering
\resizebox{\textwidth}{!}{%
\begin{tabular}{c ccc ccc ccc ccc ccc}
\toprule
& \multicolumn{15}{c}{\textbf{Failure Detection} (ID: ImageNet-1k / OOD source below)} \\
\cmidrule(lr){2-16}
$k$ & \multicolumn{3}{c}{iNaturalist} & \multicolumn{3}{c}{SUN} & \multicolumn{3}{c}{Places} & \multicolumn{3}{c}{Texture} & \multicolumn{3}{c}{Average} \\
\cmidrule(lr){2-4}\cmidrule(lr){5-7}\cmidrule(lr){8-10}\cmidrule(lr){11-13}\cmidrule(lr){14-16}
& FPR$\downarrow$ & AURC$\downarrow$ & ROC$\uparrow$ & FPR$\downarrow$ & AURC$\downarrow$ & ROC$\uparrow$ & FPR$\downarrow$ & AURC$\downarrow$ & ROC$\uparrow$ & FPR$\downarrow$ & AURC$\downarrow$ & ROC$\uparrow$ & FPR$\downarrow$ & AURC$\downarrow$ & ROC$\uparrow$ \\
\midrule
\multicolumn{16}{c}{\textit{ViT-B/16}} \\
\midrule
5 & 54.01 & 157.02 & 81.71 & 57.66 & 164.23 & 80.90 & 59.36 & 166.83 & 80.27 & 63.00 & 101.33 & 79.37 & \textbf{58.51} & 147.35 & 80.56 \\
10 & 55.79 & 148.55 & 84.87 & 59.21 & 155.99 & 83.76 & 60.81 & 159.56 & 82.89 & 64.15 & 95.02 & 82.05 & 59.99 & 139.78 & 83.39 \\
20 & 58.34 & 147.71 & 85.85 & 60.88 & 155.20 & 84.52 & 61.81 & 159.21 & 83.57 & 65.83 & 94.08 & 82.78 & 61.72 & \textbf{139.05} & 84.18 \\
30 & 60.19 & 149.17 & 85.90 & 62.66 & 156.37 & 84.54 & 63.59 & 160.49 & 83.57 & 66.98 & 94.69 & 82.78 & 63.36 & 140.18 & \textbf{84.20} \\
35 & 60.73 & 150.00 & 85.85 & 63.40 & 157.07 & 84.49 & 63.87 & 161.22 & 83.51 & 67.35 & 95.13 & 82.71 & 63.84 & 140.86 & 84.14 \\
50 & 62.81 & 152.06 & 85.69 & 64.79 & 158.82 & 84.34 & 65.45 & 162.99 & 83.36 & 67.89 & 96.20 & 82.53 & 65.23 & 142.52 & 83.98 \\
100 & 65.61 & 156.53 & 85.22 & 67.20 & 162.62 & 83.91 & 67.79 & 166.86 & 82.93 & 69.30 & 98.74 & 81.99 & 67.47 & 146.19 & 83.51 \\
500 & 70.01 & 165.24 & 84.20 & 71.28 & 169.88 & 83.01 & 71.01 & 174.07 & 82.06 & 72.08 & 104.87 & 80.66 & 71.10 & 153.52 & 82.48 \\
1000 & 70.85 & 167.14 & 83.81 & 71.70 & 170.75 & 82.86 & 71.70 & 175.33 & 81.84 & 73.12 & 105.84 & 80.36 & 71.84 & 154.76 & 82.22 \\
\midrule
\multicolumn{16}{c}{\textit{ViT-B/32}} \\
\midrule
5 & 58.34 & 178.07 & 80.24 & 60.43 & 182.51 & 79.83 & 61.53 & 184.44 & 79.30 & 64.58 & 112.56 & 78.33 & \textbf{61.22} & 164.40 & 79.42 \\
10 & 59.27 & 167.83 & 83.57 & 61.77 & 174.49 & 82.52 & 62.40 & 176.95 & 81.90 & 65.79 & 106.10 & 81.05 & 62.31 & 156.35 & 82.26 \\
20 & 60.85 & 165.42 & 84.82 & 63.24 & 172.53 & 83.49 & 63.89 & 174.95 & 82.90 & 66.91 & 104.43 & 82.01 & 63.72 & 154.34 & 83.31 \\
30 & 61.72 & 165.49 & 85.14 & 64.17 & 172.24 & 83.80 & 64.65 & 174.74 & 83.20 & 67.33 & 104.28 & 82.24 & 64.47 & \textbf{154.19} & 83.60 \\
35 & 62.40 & 165.86 & 85.18 & 64.43 & 172.39 & 83.85 & 64.95 & 174.94 & 83.25 & 67.39 & 104.45 & 82.25 & 64.79 & 154.41 & \textbf{83.63} \\
50 & 63.88 & 167.16 & 85.17 & 65.66 & 173.17 & 83.89 & 65.28 & 175.71 & 83.29 & 67.98 & 105.09 & 82.19 & 65.70 & 155.28 & \textbf{83.63} \\
100 & 66.16 & 170.86 & 84.86 & 67.31 & 176.00 & 83.69 & 67.31 & 178.38 & 83.10 & 69.46 & 107.28 & 81.78 & 67.56 & 158.13 & 83.36 \\
500 & 70.83 & 179.53 & 83.90 & 71.16 & 183.37 & 82.96 & 70.85 & 185.38 & 82.37 & 73.37 & 114.10 & 80.43 & 71.56 & 165.59 & 82.42 \\
1000 & 71.68 & 181.68 & 83.57 & 71.96 & 184.72 & 82.83 & 71.62 & 186.94 & 82.17 & 74.19 & 115.86 & 80.03 & 72.36 & 167.30 & 82.15 \\
\bottomrule
\end{tabular}%
}
\caption{Failure detection performance of CoRE under different candidate-set sizes $k$ on the standard benchmark, using ImageNet-1k as the ID dataset with ViT-B/16 and ViT-B/32 CLIP encoders. ROC denotes AUROC, and $k=35$ is the default determined by Eq.~(7) in the main paper and used throughout the main paper. Results at $k=500$ and $k=1000$ are computed in double precision. Best average results are in bold.}
\label{tab:supp_k_standard}
\end{table*}

\subsection{Robustness Across Various Values of $k$}
\label{sec:robust_k}

Tables~\ref{tab:supp_k_standard} and \ref{tab:supp_k_openood} report the failure detection performance of CoRE for $k \in \{5, 10, 20, 30, 35, 50, 100, 500, 1000\}$ on the standard and OpenOOD benchmarks, with all other settings identical to the main experiments.
For $k$ up to 100, the average AUROC varies within roughly 3.6 points on the standard benchmark with ViT-B/16, from 80.56 to 84.20, and even less among moderate sizes, staying within 0.3 points for $k \in [20, 50]$. 
The default $k=35$ determined by Eq.~(7) in the main paper with $\rho=0.95$ is moreover not uniformly optimal. 
A smaller $k$ yields the best average FPR95 on every benchmark and backbone, with $k=5$ attaining the lowest value in all six settings, and the best average AUROC is attained at values of $k$ ranging from 10 to 50 depending on the benchmark and backbone, in some settings jointly by two adjacent values of $k$.
This confirms that $k$ was fixed from the model's confusion statistics on ID data rather than tuned for detection performance, and that CoRE does not rely on a finely chosen candidate-set size.
This robustness, however, holds only as long as the candidate set remains compact. 
The two largest settings, $k=500$ and $k=C=1000$, show what happens when the candidate set is no longer restricted: performance degrades steadily once $k$ grows beyond the moderate range.
For $k=C$ there is no $(k{+}1)$-th class, so we use the untruncated form of Eqs.~(3) and (4) of the main paper, where $H_0$ is computed over all $C$ classes and $H_1$ over the remaining $C-1$ classes after renormalization.

On the standard benchmark, the average AUROC drops from 84.14 at the default $k=35$ to 82.22 at $k=1000$ with ViT-B/16 and from 83.63 to 82.15 with ViT-B/32, while the average FPR95 rises from 63.84 to 71.84 and from 64.79 to 72.36, respectively. 
The same trend holds on the OpenOOD benchmark, where the average AUROC with ViT-B/16 falls from 77.50 to 73.16 on the near-OOD group and from 84.75 to 82.43 on the far-OOD group.
This behavior is consistent with the analyses of prior work, which observe that low-probability tail classes~\cite{gen} and inactive logits~\cite{logitgap} can introduce noise into OOD detection scores. 
Our results show that the same phenomenon also arises in failure detection, where the failure set contains misclassified ID samples in addition to OOD samples, and they support restricting the score to a compact candidate set rather than the full label space.

\begin{table*}[t]
\centering
\resizebox{\textwidth}{!}{%
\begin{tabular}{c ccc ccc ccc ccc ccc ccc ccc}
\toprule
& \multicolumn{21}{c}{\textbf{Failure Detection} (ID: ImageNet-1k, OOD: OpenOOD)} \\
\cmidrule(lr){2-22}
& \multicolumn{9}{c}{Near-OOD} & \multicolumn{12}{c}{Far-OOD} \\
\cmidrule(lr){2-10}\cmidrule(lr){11-22}
$k$ & \multicolumn{3}{c}{SSB-hard} & \multicolumn{3}{c}{NINCO} & \multicolumn{3}{c}{Average} & \multicolumn{3}{c}{iNaturalist} & \multicolumn{3}{c}{Texture} & \multicolumn{3}{c}{OpenImage-O} & \multicolumn{3}{c}{Average} \\
\cmidrule(lr){2-4}\cmidrule(lr){5-7}\cmidrule(lr){8-10}\cmidrule(lr){11-13}\cmidrule(lr){14-16}\cmidrule(lr){17-19}\cmidrule(lr){20-22}
& FPR$\downarrow$ & AURC$\downarrow$ & ROC$\uparrow$ & FPR$\downarrow$ & AURC$\downarrow$ & ROC$\uparrow$ & FPR$\downarrow$ & AURC$\downarrow$ & ROC$\uparrow$ & FPR$\downarrow$ & AURC$\downarrow$ & ROC$\uparrow$ & FPR$\downarrow$ & AURC$\downarrow$ & ROC$\uparrow$ & FPR$\downarrow$ & AURC$\downarrow$ & ROC$\uparrow$ & FPR$\downarrow$ & AURC$\downarrow$ & ROC$\uparrow$ \\
\midrule
\multicolumn{22}{c}{\textit{ViT-B/16}} \\
\midrule
5 & 72.82 & 299.08 & 75.05 & 58.96 & 112.67 & 79.58 & \textbf{65.89} & 205.87 & 77.31 & 53.79 & 173.21 & 81.69 & 59.43 & 99.57 & 80.13 & 55.24 & 247.34 & 81.48 & \textbf{56.15} & 173.38 & 81.10 \\
10 & 74.39 & 300.26 & 75.75 & 60.95 & 109.01 & 81.46 & 67.67 & \textbf{204.64} & \textbf{78.60} & 55.39 & 164.59 & 84.84 & 62.17 & 93.83 & 82.77 & 56.35 & 238.39 & 84.49 & 57.97 & 165.60 & 84.03 \\
20 & 76.22 & 306.77 & 75.19 & 63.09 & 111.27 & 81.35 & 69.65 & 209.02 & 78.27 & 58.01 & 164.18 & 85.76 & 63.97 & 93.47 & 83.37 & 58.54 & 238.38 & 85.31 & 60.17 & \textbf{165.34} & \textbf{84.82} \\
30 & 77.43 & 311.49 & 74.60 & 64.63 & 113.84 & 80.88 & 71.03 & 212.66 & 77.74 & 60.00 & 165.70 & 85.83 & 65.54 & 94.31 & 83.31 & 60.27 & 240.51 & 85.31 & 61.94 & 166.84 & \textbf{84.82} \\
35 & 77.69 & 313.31 & 74.35 & 65.34 & 114.94 & 80.65 & 71.51 & 214.13 & 77.50 & 60.64 & 166.54 & 85.78 & 66.23 & 94.81 & 83.23 & 61.13 & 241.60 & 85.25 & 62.67 & 167.65 & 84.75 \\
50 & 78.42 & 317.19 & 73.83 & 66.75 & 117.66 & 80.08 & 72.59 & 217.42 & 76.96 & 62.19 & 168.63 & 85.63 & 67.00 & 96.12 & 82.98 & 62.88 & 244.33 & 85.06 & 64.02 & 169.69 & 84.56 \\
100 & 79.93 & 323.35 & 72.96 & 69.96 & 122.99 & 78.98 & 74.95 & 223.17 & 75.97 & 64.96 & 173.16 & 85.18 & 68.83 & 99.10 & 82.36 & 66.17 & 250.14 & 84.53 & 66.65 & 174.13 & 84.02 \\
500 & 81.34 & 333.70 & 71.42 & 73.60 & 132.73 & 76.97 & 77.47 & 233.21 & 74.19 & 69.43 & 181.95 & 84.19 & 71.37 & 105.50 & 80.97 & 70.38 & 261.69 & 83.29 & 70.39 & 183.05 & 82.82 \\
1000 & 81.95 & 339.61 & 70.54 & 74.39 & 136.95 & 75.79 & 78.17 & 238.28 & 73.16 & 70.27 & 184.03 & 83.80 & 72.07 & 106.34 & 80.67 & 71.35 & 264.38 & 82.81 & 71.23 & 184.92 & 82.43 \\
\midrule
\multicolumn{22}{c}{\textit{ViT-B/32}} \\
\midrule
5 & 73.68 & 354.64 & 74.61 & 60.64 & 123.34 & 79.36 & \textbf{67.16} & 238.99 & 76.98 & 57.61 & 194.67 & 80.38 & 61.61 & 109.49 & 79.24 & 57.44 & 285.73 & 80.33 & \textbf{58.89} & 196.63 & 79.98 \\
10 & 76.24 & 356.80 & 75.24 & 62.54 & 118.65 & 81.40 & 69.39 & \textbf{237.72} & \textbf{78.32} & 58.35 & 183.91 & 83.72 & 62.87 & 102.37 & 82.15 & 58.05 & 275.19 & 83.49 & 59.75 & 187.15 & 83.12 \\
20 & 77.77 & 362.59 & 74.85 & 64.30 & 119.68 & 81.59 & 71.03 & 241.14 & 78.22 & 59.50 & 181.41 & 84.98 & 63.84 & 100.40 & 83.21 & 59.69 & 273.49 & 84.63 & 61.01 & \textbf{185.10} & 84.27 \\
30 & 78.30 & 366.34 & 74.39 & 65.61 & 121.34 & 81.32 & 71.96 & 243.84 & 77.86 & 61.16 & 181.62 & 85.28 & 64.57 & 100.26 & 83.46 & 61.35 & 274.02 & 84.90 & 62.36 & 185.30 & 84.55 \\
35 & 78.42 & 367.86 & 74.18 & 65.76 & 122.21 & 81.15 & 72.09 & 245.03 & 77.66 & 61.57 & 182.06 & 85.31 & 64.72 & 100.43 & 83.47 & 61.93 & 274.58 & 84.93 & 62.74 & 185.69 & \textbf{84.57} \\
50 & 78.87 & 371.21 & 73.72 & 67.08 & 124.61 & 80.65 & 72.98 & 247.91 & 77.19 & 63.26 & 183.53 & 85.29 & 65.95 & 101.26 & 83.39 & 63.26 & 276.43 & 84.88 & 64.16 & 187.08 & 84.52 \\
100 & 79.62 & 377.09 & 72.90 & 69.52 & 130.18 & 79.52 & 74.57 & 253.63 & 76.21 & 66.26 & 187.58 & 84.96 & 66.91 & 103.91 & 82.94 & 65.80 & 281.56 & 84.48 & 66.32 & 191.02 & 84.13 \\
500 & 81.12 & 386.74 & 71.51 & 73.17 & 141.86 & 77.18 & 77.15 & 264.30 & 74.34 & 70.41 & 197.05 & 83.94 & 71.85 & 110.98 & 81.51 & 70.40 & 293.89 & 83.21 & 70.89 & 200.64 & 82.89 \\
1000 & 81.73 & 391.36 & 70.89 & 74.17 & 146.46 & 76.06 & 77.95 & 268.91 & 73.47 & 71.51 & 199.43 & 83.59 & 71.80 & 112.71 & 81.11 & 71.32 & 297.16 & 82.73 & 71.54 & 203.10 & 82.47 \\
\bottomrule
\end{tabular}%
}
\caption{Failure detection performance of CoRE under different candidate-set sizes $k$ on the OpenOOD benchmark with ViT-B/16 and ViT-B/32 CLIP encoders. ROC denotes AUROC, and $k=35$ is the default determined by Eq.~(7) and used throughout the main paper. Results at $k=500$ and $k=1000$ are computed in double precision. Best average results are in bold.}
\label{tab:supp_k_openood}
\end{table*}

\section{Temperature Sweeping}
The temperature controls which aspect of the similarity distribution a score can access.
At $\tau=1$, the softmax preserves the fine-grained structure among the competing classes, and shape-based scores such as CoRE dominate. 
At $\tau=0.01$, the softmax saturates toward one-hot, destroying the residual structure that CoRE measures, while the magnitude of the top-1 similarity that MSP and Entropy read is amplified, so magnitude-based scores prevail in this regime. 
The two regimes reflect complementary sources of failure information that no existing score exploits at once. 
Following the standard protocol of MCM~\cite{mcm}, we use $\tau=1$ as the default in all experiments.

Table~\ref{tab:supp_temperature} reports the full failure detection results across $\tau \in \{0.01, 0.1, 0.5, 1, 10\}$ referenced in Sec.~4.3 of the main paper. Following the protocol of MCM, all main experiments apply the softmax directly to the raw cosine similarities with $\tau=1$, without the learned logit scale of CLIP. 
The results reveal that each family of scores has its own operating range of the temperature. 
Magnitude based scores read how large the top-1 probability is, and they require a saturated distribution to expose this information. 
MSP, which coincides with MCM at $\tau=0.01$, reaches its best average FPR95 at the native scale, and Entropy similarly improves, while both degrade sharply once the distribution flattens at moderate temperatures. 
CoRE instead reads the fine-grained structure among the competing classes, which is preserved when the distribution is not saturated. 
Its performance is stable over $\tau \in [0.1, 10]$, with the average FPR95 ranging from 62.33 to 64.04 and the average AUROC from 84.12 to 84.42, and degrades to 70.28 FPR95 at $\tau = 0.01$, where the softmax collapses toward a one-hot distribution and the residual structure that the score measures is erased.
At $\tau = 10$ the distribution is nearly uniform and the entropy differences fall to the order of $10^{-6}$ bits, yet the ranking of the samples is preserved.

Two baselines delimit this picture. 
LogitGap~\cite{logitgap} is invariant to the temperature because dividing all logits by a constant rescales the score without changing the relative order of any two samples, so its single result covers every temperature setting, and CoRE outperforms this temperature free reference across the entire range $\tau \in [0.1, 10]$. 
GEN~\cite{gen} lies at the opposite extreme. 
Its original orientation is valid only at $\tau = 0.01$, and for every $\tau \geq 0.1$ the score ordering is inverted, with an AUROC of about 35.
At $\tau = 1$ we report the sign-flipped score as in the main paper, marked with $^{*}$ in Table~\ref{tab:supp_temperature}, whose AUROC of 65.26 corresponds to 34.74 in the original orientation.

These observations explain why we fix $\tau=1$ for all methods in the main experiments. 
No single temperature is favorable to every score family, and the MCM~\cite{mcm} protocol provides a common reference point that has been adopted by prior zero-shot OOD detection work~\cite{glmcm, cma, mod, cover}. 
At the same time, the table makes the limitation stated in the main paper concrete. 
The strongest single configuration on this benchmark is a magnitude based score evaluated at the native scale, whereas CoRE is the strongest score wherever the fine-grained structure of the distribution is available. 
Shape and magnitude therefore carry complementary failure information that no current score captures at once, and we leave a formulation that jointly exploits both to future work.

\begin{table}[t]
\centering
\small
\setlength{\tabcolsep}{0.8mm}
\begin{tabular}{ll ccccc}
\toprule
Metric & Method & $\tau{=}0.01$ & $\tau{=}0.1$ & $\tau{=}0.5$ & \cellcolor{gray!15}$\tau{=}1$ & $\tau{=}10$ \\
\midrule
\multirow{5}{*}{FPR95$\downarrow$}
& MCM      & \textbf{55.82} & 71.62 & 72.21 & \cellcolor{gray!15}72.25 & 72.31 \\
& Entropy  & 56.32 & 87.74 & 87.12 & \cellcolor{gray!15}87.00 & 86.86 \\
& GEN      & 70.82 & 99.17 & 99.16 & \cellcolor{gray!15}91.64$^{*}$ & 99.16 \\
& LogitGap & 69.96 & 69.96 & 69.96 & \cellcolor{gray!15}69.96 & 69.96 \\
& CoRE (Ours) & 70.28 & \textbf{62.33} & \textbf{63.75} & \cellcolor{gray!15}\textbf{63.84} & \textbf{64.04} \\
\midrule
\multirow{5}{*}{AUROC$\uparrow$}
& MCM      & \textbf{85.44} & 82.26 & 82.08 & \cellcolor{gray!15}82.06 & 82.04 \\
& Entropy  & 85.28 & 66.28 & 64.15 & \cellcolor{gray!15}63.92 & 63.72 \\
& GEN      & 82.17 & 35.00 & 34.75 & \cellcolor{gray!15}65.26$^{*}$ & 34.73 \\
& LogitGap & 82.87 & 82.87 & 82.87 & \cellcolor{gray!15}82.87 & 82.87 \\
& CoRE (Ours) & 72.80 & \textbf{84.42} & \textbf{84.17} & \cellcolor{gray!15}\textbf{84.14} & \textbf{84.12} \\
\midrule
\multirow{5}{*}{AURC$\downarrow$}
& MCM      & \textbf{131.08} & 154.34 & 155.48 & \cellcolor{gray!15}155.60 & 155.70 \\
& Entropy  & 131.91 & 241.68 & 247.87 & \cellcolor{gray!15}248.76 & 249.57 \\
& GEN      & 153.64 & 475.52 & 474.74 & \cellcolor{gray!15}259.57$^{*}$ & 474.30 \\
& LogitGap & 150.85 & 150.85 & 150.85 & \cellcolor{gray!15}150.85 & 150.85 \\
& CoRE (Ours) & 183.54 & \textbf{138.55} & \textbf{140.60} & \cellcolor{gray!15}\textbf{140.86} & \textbf{141.07} \\
\bottomrule
\end{tabular}
\caption{Effect of temperature $\tau$ on failure detection with CLIP ViT-B/16, averaged over the four standard OOD datasets (ID: ImageNet-1k). Best results in each column are in bold. $^{*}$ denotes sign-flipped GEN. Results at $\tau=10$ are computed in double precision to mitigate numerical precision issues.}
\label{tab:supp_temperature}
\end{table}

\section{Group-wise Entropy Statistics}
\label{sec:group_stats}

Table~\ref{tab:group_stats} reports the full statistics behind Table~1 of the main paper and extends them to four temperatures.
For each of the three groups, we report the mean, standard deviation, median, and quartiles of four quantities, namely the entropy $H_{\mathrm{full}}$ of the full $C$-way distribution, the truncated entropies $H_0$ and $H_1$ of Eq.~(6) of the main paper with $k=35$, and the score $S = H_1 - H_0$.
As in the main paper, each entropy is reported as its gap to the maximum entropy, $\log_2 C - H_{\mathrm{full}}$ and $\log_2 k - H$, so that zero corresponds to a uniform distribution and a larger value to a more peaked one.
The statistics are computed with CLIP ViT-B/16 over all 50{,}000 ImageNet-1k validation images, of which 33{,}517 are correctly classified, and all 35{,}640 images of the four standard OOD datasets, without the balanced subsampling of the evaluation protocol.
Since the gaps shrink rapidly as the temperature increases, each temperature is reported in its own unit.

\paragraph{Moderate and high temperatures.}
For $\tau \geq 0.1$, the mean change is the largest for correctly classified ID samples, followed by misclassified ID samples and OOD samples, with ratios of about $4.8:2.2:1$ at $\tau=0.1$, $4.1:2.1:1$ at $\tau=1$, and $4.0:2.1:1$ at $\tau=10$.
The median change of correctly classified ID samples is between $2.1$ and $2.5$ times that of misclassified ID samples and between $5.2$ and $6.5$ times that of OOD samples, and its lower quartile exceeds the median of the former and the upper quartile of the latter at each of these temperatures.
The absolute scale of the change shrinks by roughly two orders of magnitude for each tenfold increase of the temperature, whereas the relative pattern across the three groups is preserved.
This agrees with Table~\ref{tab:supp_temperature}, where the failure detection AUROC of CoRE stays between 84.12 and 84.42 over the same temperatures.

\paragraph{Low temperature.}
At $\tau=0.01$ the softmax saturates, and the top-$k$ entropy of correctly classified ID samples drops to $1.25$ bits on average, far below the maximum of $\log_2 35 \approx 5.13$ bits.
The mean change is still the largest for correctly classified ID samples, but the standard deviation within this group, $1.33$ bits, exceeds its mean difference to misclassified ID samples, $1.10$ bits, and to OOD samples, $0.91$ bits.
Its lower quartile of $0.43$ bits accordingly falls below the upper quartiles of both failure groups, and the order of the two failure groups is reversed, which is consistent with the drop of the failure detection AUROC of CoRE from $84.14$ at $\tau=1$ to $72.80$ at $\tau=0.01$ in Table~\ref{tab:supp_temperature}.
The full entropy behaves in the opposite way.
At $\tau=0.01$ its group means are separated by $1.50$ and $2.13$ bits against standard deviations between $1.35$ and $1.79$ bits, whereas at $\tau=1$ the means of correctly classified and misclassified ID samples differ by only $0.31$ against standard deviations of about $2$ in the corresponding unit.
This agrees with the Entropy baseline, whose AUROC is $85.28$ at $\tau=0.01$ and $63.92$ at $\tau=1$.

\paragraph{Single entropy terms.}
The statistics at $\tau=1$ also show why neither entropy term is sufficient on its own.
Before the removal, the gap of OOD samples differs from that of correctly classified ID samples by $1.91$, which is larger than the standard deviation of either group, but the gap of misclassified ID samples differs by only $0.46$, about a third of the standard deviation within each of the two groups.
After the removal, the gaps of correctly classified and misclassified ID samples are almost identical, $1.71$ and $1.78$.
The difference of the two terms separates both failure groups, since the mean of $S$ for correctly classified ID samples exceeds that of misclassified ID samples by $0.54$, comparable to the standard deviations of $0.66$ and $0.44$ within the two groups, and exceeds that of OOD samples by $0.84$.
This is consistent with the ablation in Table~4 of the main paper, where $-H_0$, $-H_1$, and $S$ obtain an average AUROC of $77.02$, $67.73$, and $84.14$, respectively.

\begin{table*}[t]
\centering
\small
\setlength{\tabcolsep}{4pt}
\resizebox{\textwidth}{!}{%
\begin{tabular}{lcccccccc}
\toprule
 & \multicolumn{2}{c}{$\log_2 C - H_{\mathrm{full}}$} & \multicolumn{2}{c}{$\log_2 k - H_0$} & \multicolumn{2}{c}{$\log_2 k - H_1$} & \multicolumn{2}{c}{$S = H_1 - H_0$} \\
\cmidrule(lr){2-3} \cmidrule(lr){4-5} \cmidrule(lr){6-7} \cmidrule(lr){8-9}
Group & Mean $\pm$ Std & Median [Q25, Q75] & Mean $\pm$ Std & Median [Q25, Q75] & Mean $\pm$ Std & Median [Q25, Q75] & Mean $\pm$ Std & Median [Q25, Q75] \\
\midrule
\multicolumn{9}{l}{$\tau = 0.01$ (unit: bits)} \\
Correct ID       & $8.45 \pm 1.35$ & 8.79 [7.78, 9.52] & $3.88 \pm 1.03$ & 4.10 [3.24, 4.76] & $2.29 \pm 1.10$ & 2.20 [1.42, 3.06] & $1.58 \pm 1.33$ & 1.43 [0.43, 2.64] \\
Misclassified ID & $6.95 \pm 1.56$ & 7.21 [5.91, 8.15] & $2.64 \pm 1.08$ & 2.67 [1.79, 3.48] & $2.16 \pm 1.11$ & 2.04 [1.25, 2.94] & $0.48 \pm 0.77$ & 0.25 [0.03, 0.75] \\
OOD              & $4.82 \pm 1.79$ & 4.44 [3.47, 5.87] & $1.64 \pm 1.10$ & 1.34 [0.81, 2.20] & $0.97 \pm 0.66$ & 0.79 [0.51, 1.24] & $0.67 \pm 0.84$ & 0.33 [0.14, 0.85] \\
\midrule
\multicolumn{9}{l}{$\tau = 0.1$ (unit: $10^{-2}$ bits)} \\
Correct ID       & $6.71 \pm 2.00$ & 6.52 [5.24, 7.96] & $3.66 \pm 2.00$ & 3.29 [2.19, 4.72] & $1.97 \pm 1.35$ & 1.61 [0.99, 2.56] & $1.69 \pm 1.25$ & 1.40 [0.80, 2.24] \\
Misclassified ID & $6.52 \pm 1.93$ & 6.38 [5.10, 7.72] & $2.79 \pm 1.94$ & 2.28 [1.35, 3.76] & $2.04 \pm 1.49$ & 1.63 [0.97, 2.70] & $0.76 \pm 0.67$ & 0.56 [0.28, 1.01] \\
OOD              & $4.63 \pm 1.34$ & 4.51 [3.64, 5.48] & $1.04 \pm 0.75$ & 0.83 [0.55, 1.27] & $0.69 \pm 0.45$ & 0.57 [0.39, 0.84] & $0.35 \pm 0.43$ & 0.22 [0.11, 0.41] \\
\midrule
\multicolumn{9}{l}{$\tau = 1$ (unit: $10^{-4}$ bits)} \\
Correct ID       & $6.57 \pm 2.18$ & 6.26 [5.00, 7.75] & $2.82 \pm 1.41$ & 2.58 [1.79, 3.58] & $1.71 \pm 1.11$ & 1.44 [0.91, 2.21] & $1.11 \pm 0.66$ & 1.00 [0.62, 1.47] \\
Misclassified ID & $6.26 \pm 1.93$ & 6.05 [4.87, 7.37] & $2.36 \pm 1.52$ & 1.98 [1.22, 3.12] & $1.78 \pm 1.23$ & 1.47 [0.90, 2.33] & $0.57 \pm 0.44$ & 0.47 [0.25, 0.78] \\
OOD              & $4.82 \pm 1.55$ & 4.62 [3.67, 5.75] & $0.91 \pm 0.58$ & 0.76 [0.52, 1.12] & $0.64 \pm 0.39$ & 0.54 [0.38, 0.78] & $0.27 \pm 0.28$ & 0.19 [0.10, 0.33] \\
\midrule
\multicolumn{9}{l}{$\tau = 10$ (unit: $10^{-6}$ bits)} \\
Correct ID       & $6.57 \pm 2.22$ & 6.24 [4.98, 7.75] & $2.75 \pm 1.36$ & 2.52 [1.76, 3.48] & $1.68 \pm 1.09$ & 1.42 [0.90, 2.17] & $1.06 \pm 0.62$ & 0.97 [0.61, 1.41] \\
Misclassified ID & $6.25 \pm 1.95$ & 6.03 [4.85, 7.35] & $2.32 \pm 1.49$ & 1.96 [1.21, 3.06] & $1.76 \pm 1.21$ & 1.45 [0.89, 2.30] & $0.56 \pm 0.42$ & 0.46 [0.24, 0.76] \\
OOD              & $4.85 \pm 1.58$ & 4.63 [3.67, 5.78] & $0.90 \pm 0.57$ & 0.75 [0.52, 1.11] & $0.63 \pm 0.38$ & 0.54 [0.38, 0.78] & $0.27 \pm 0.27$ & 0.18 [0.10, 0.33] \\
\bottomrule
\end{tabular}}
\caption{Group-wise statistics of the entropies and the CoRE score with CLIP ViT-B/16 on the standard benchmark (ID: ImageNet-1k, $k{=}35$, $C{=}1000$). $H_{\mathrm{full}}$ is the entropy of the full $C$-way distribution, and $H_0$ and $H_1$ are the top-$k$ entropies before and after the predicted class is removed. Each entropy is reported as its gap to the maximum entropy, where zero corresponds to a uniform distribution and a larger value to a more peaked one. Each temperature block uses the unit given in its header.}
\label{tab:group_stats}
\end{table*}

\section{Theoretical Analysis of the CoRE Score}
\label{sec:decomposition}
This section gives a mathematical characterization of the collapse measured by CoRE and relates it to the empirical results.

\paragraph{Notation.}
We follow Eq.~(6) of the main paper, where $k$ is the candidate set size, $\tilde{\boldsymbol{p}}$ is the renormalized distribution over the classes ranked from first to $k$-th, and $\tilde{\boldsymbol{q}}$ is the renormalized distribution over the classes ranked from second to $(k{+}1)$-th. 
We define
\begin{align}
m &= \tilde{p}_1 = \frac{p_{(1)}}{\sum_{j=1}^{k} p_{(j)}}, \\
\pi_i &= \frac{p_{(i+1)}}{\sum_{j=2}^{k} p_{(j)}}, \quad i=1,\dots,k-1, \\
\alpha &= \tilde{q}_k = \frac{p_{(k+1)}}{\sum_{j=2}^{k+1} p_{(j)}},
\end{align}
so that $m$ is the share of the predicted class within the top-$k$ candidates, $\boldsymbol{\pi}=(\pi_1,\dots,\pi_{k-1})$ is the renormalized distribution over the remaining classes ranked from second to $k$-th, and $\alpha$ is the share of the $(k{+}1)$-th class that newly enters the candidate set after the removal. 
We write $h(x)=-x\log_2 x-(1-x)\log_2(1-x)$ for the binary entropy.

\paragraph{Decomposition.}
With this notation, $\tilde{\boldsymbol{p}}=\bigl(m,\,(1-m)\boldsymbol{\pi}\bigr)$ and $\tilde{\boldsymbol{q}}=\bigl((1-\alpha)\boldsymbol{\pi},\,\alpha\bigr)$. Applying the chain rule of entropy to each distribution gives
\begin{align}
H_0 &= h(m)+(1-m)\,H(\boldsymbol{\pi}), \\
H_1 &= h(\alpha)+(1-\alpha)\,H(\boldsymbol{\pi}),
\end{align}
and subtracting the two yields
\begin{equation}
S = H_1-H_0 = (m-\alpha)\,H(\boldsymbol{\pi})-\bigl[h(m)-h(\alpha)\bigr].
\label{eq:decomp_supp}
\end{equation}
This is an identity, not an approximation. 
Since $m$ is the largest of the $k$ shares in $\tilde{\boldsymbol{p}}$ and $\alpha$ is the smallest of the $k$ shares in $\tilde{\boldsymbol{q}}$, we have $m\ge 1/k\ge\alpha$, so $m-\alpha\ge 0$ always holds. 
The score therefore depends on the candidate distribution only through the three quantities $m$, $\alpha$, and $H(\boldsymbol{\pi})$.

\paragraph{Range.}
The score satisfies $-1\le S\le\log_2 k$, which is $5.13$ bits for $k=35$. 
The lower bound follows from $(m-\alpha)H(\boldsymbol{\pi})\ge 0$, $h(\alpha)\ge 0$, and $h(m)\le 1$, and the upper bound from $H_1\le\log_2 k$ and $H_0\ge 0$.

\paragraph{Interpretation.}
$H_0$ is the entropy of the top-$k$ candidates, namely the uncertainty of the model among its $k$ most plausible classes. 
$\tilde{\boldsymbol{q}}$ is the distribution over the top-ranked candidates conditioned on the event that the predicted class is not the answer, so $H_1$ is the uncertainty among the $k$ candidates that remain under the hypothesis that the prediction is wrong. 
The collapse $S=H_1-H_0$ thus measures how much the uncertainty changes once the prediction is assumed to be wrong. 
Empirically, for a correct prediction this hypothesis leaves the model considerably more uncertain, whereas for a misclassified ID or an OOD input the model is already uncertain, so the increase is comparatively small.

\paragraph{Consistency with the empirical results.}
The group-wise statistics in Table~\ref{tab:group_stats} agree with this reading. 
At $\tau=1$, both $H_0$ and $H_1$ are very close to $\log_2 35\approx 5.129$ bits in all three groups, so the top-$35$ distribution is nearly uniform, yet the difference $S$ preserves the order of correct ID, misclassified ID, and OOD samples, with group means in the ratio $4.1:2.1:1$.
Neither $-H_0$ nor $-H_1$ separates the groups well on its own, which is consistent with Table~4 of the main paper, where the two single-term variants obtain an average AUROC of $77.02$ and $67.73$ on the standard benchmark with ViT-B/16 while their difference obtains $84.14$. 
The decomposition above also shows that the score is a function of relative shares within the candidate set, namely of the shape of the distribution rather than the absolute magnitude of the top-1 similarity. 
This is consistent with Table~\ref{tab:supp_temperature}, where CoRE is stable over $\tau\in[0.1,10]$ and degrades at $\tau=0.01$, where the softmax saturates.

\begin{table*}[t]
\centering
\resizebox{\linewidth}{!}{%
\begin{tabular}{l ccc ccc ccc ccc ccc}
\toprule
& \multicolumn{3}{c}{iNaturalist} & \multicolumn{3}{c}{SUN}
& \multicolumn{3}{c}{Places} & \multicolumn{3}{c}{Texture}
& \multicolumn{3}{c}{Average} \\
\cmidrule(lr){2-4} \cmidrule(lr){5-7} \cmidrule(lr){8-10}
\cmidrule(lr){11-13} \cmidrule(lr){14-16}
Methods & FPR$\downarrow$ & AURC$\downarrow$ & ROC$\uparrow$
        & FPR$\downarrow$ & AURC$\downarrow$ & ROC$\uparrow$
        & FPR$\downarrow$ & AURC$\downarrow$ & ROC$\uparrow$
        & FPR$\downarrow$ & AURC$\downarrow$ & ROC$\uparrow$
        & FPR$\downarrow$ & AURC$\downarrow$ & ROC$\uparrow$ \\
\midrule
MCM      & 71.66 & 153.91 & 83.94 & 72.49 & 156.74 & 83.38 & 72.41 & 158.55 & 82.76 & 73.81 & 99.24 & 79.75 & 72.59 & 142.11 & 82.46 \\
Entropy  & 92.49 & 330.66 & 51.55 & 86.00 & 240.07 & 66.75 & 87.31 & 250.79 & 65.10 & 87.76 & 174.65 & 60.20 & 88.39 & 249.04 & 60.90 \\
CMA      & 73.99 & 158.04 & 83.89 & 74.74 & 161.79 & 83.01 & 74.32 & 162.62 & 82.59 & 75.03 & 101.47 & 79.65 & 74.52 & 145.98 & 82.29 \\
MoD      & 78.66 & 181.69 & 79.15 & 81.06 & 212.17 & 71.85 & 80.42 & 204.53 & 73.63 & 82.03 & 126.48 & 73.59 & 80.54 & 181.22 & 74.55 \\
LogitGap & 68.98 & 148.19 & 85.02 & 70.82 & 152.51 & 84.08 & 70.55 & 153.78 & 83.54 & 73.23 & 95.11 & 80.94 & 70.89 & 137.39 & 83.39 \\
CoRE (Ours) & \textbf{60.82} & \textbf{135.11} & \textbf{86.74} & \textbf{63.75} & \textbf{140.67} & \textbf{85.68} & \textbf{63.36} & \textbf{141.84} & \textbf{85.14} & \textbf{68.01} & \textbf{86.25} & \textbf{82.99} & \textbf{63.99} & \textbf{125.97} & \textbf{85.14} \\
\bottomrule
\end{tabular}}
\caption{Failure detection results with CLIP ViT-L/14 on the standard OOD benchmark, using ImageNet-1k as the ID dataset. ROC denotes AUROC. All methods are evaluated under the same unified setting as the main paper, including the prompt and $\tau=1$. Best results are in bold.}
\label{tab:supp_vitl14}
\end{table*}

\section{Generalization to CLIP ViT-L/14}
To examine whether the advantage of CoRE is confined to the base scale encoders used in the main paper, we repeat the failure detection evaluation on the standard OOD benchmark with CLIP ViT-L/14. 
For the larger backbone, we use the CLIP ViT-L/14 checkpoint released by OpenAI, accessed through the HuggingFace transformers implementation of CLIP, namely \texttt{openai/clip-vit-large-patch14}.
All settings are identical to the main experiments, including the prompt, the unified temperature of $\tau=1$, and the candidate set size $k=35$ transferred from ViT-B/16 without re-estimation. 
Table~\ref{tab:supp_vitl14} reports the results against MCM, Entropy, CMA~\cite{cma}, MoD~\cite{mod} and LogitGap, which cover the softmax, entropy, label expansion, layer fusion and margin families of baselines. 
CoRE achieves the best result on every OOD dataset and every metric, reducing the average FPR95 from 70.89 to 63.99 and improving the average AUROC from 83.39 to 85.14 over LogitGap, the strongest baseline. 
The improvement is at least as large as the gains reported on ViT-B/16 and ViT-B/32 in the main paper, indicating that the collapse signal that CoRE measures is not specific to a particular encoder capacity and does not diminish as the backbone becomes stronger.

\section{Generalization to a Fine-Grained ID Dataset}
To examine whether CoRE remains effective when the ID label space changes, we evaluate failure detection with Stanford Cars~\cite{cars} as the ID dataset, whose 196 fine-grained car categories differ substantially from the ImageNet-1k label space in both size and semantic granularity.
The test split serves as the ID evaluation set, the four OOD datasets of the standard OOD benchmark serve as the OOD sources, and all settings are identical to the main experiments, including the prompt and the unified temperature of $\tau=1$.

On Stanford Cars, we re-estimate the candidate set size with the same procedure of Eq.~(7) and $\rho=0.95$. 
Unlike ImageNet-1k, whose training set is large enough that Sec.~\ref{sec:data_efficient_k} subsamples it after verifying that a small fraction suffices, the entire training split of Stanford Cars contains only 8{,}144 images, which is smaller than the ImageNet subset itself, so we simply use all of them and no subsampling is involved. 
The resulting $k=12$ is substantially smaller than the $k=35$ of ImageNet-1k, which reflects that misclassifications on a fine-grained label space remain confined to a small set of sibling classes. 
The estimate remains data efficient on this dataset as well, as subsets of 800 images return $k$ within two ranks of the full estimate across two seeds.
For LogitGap~\cite{logitgap}, we follow the fixed selection rule of the original paper, which sets $N$ to 20\% of the total number of classes for datasets with a large label space, and use $N=39$ for Stanford Cars with $C=196$ accordingly.

Table~\ref{tab:supp_cars} reports the results averaged over the four OOD datasets, and we note that the per dataset variation is marginal under the balanced protocol, in which the number of misclassified ID samples bounds the size of the failure set. 
CoRE attains the lowest FPR95 and AURC on both backbones, reducing the average FPR95 over LogitGap, the strongest baseline, by 11.62 on ViT-B/16 and by 12.42 on ViT-B/32.
LogitGap retains a higher AUROC on both backbones, while CoRE remains second.
These results indicate that the collapse signal and the candidate set selection of Eq.~(7) transfer to a label space that is smaller and fine-grained.

\begin{table}[t]
\centering
\begin{tabular}{l ccc}
\toprule
Methods & FPR$\downarrow$ & AURC$\downarrow$ & AUROC$\uparrow$ \\
\midrule
\multicolumn{4}{c}{ViT-B/16 (ID accuracy 63.86\%)} \\
\midrule
MCM      & 78.64 & 315.71 & 81.79 \\
Entropy  & 92.95 & 433.71 & 69.49 \\
CMA      & 78.34 & 316.72 & 81.58 \\
LogitGap & 64.73 & 270.36 & \textbf{86.31} \\
CoRE (Ours) & \textbf{53.11} & \textbf{256.04} & 85.64 \\
\midrule
\multicolumn{4}{c}{ViT-B/32 (ID accuracy 58.62\%)} \\
\midrule
MCM      & 77.17 & 360.65 & 83.31 \\
Entropy  & 93.64 & 484.43 & 70.80 \\
CMA      & 74.08 & 355.77 & 83.19 \\
LogitGap & 61.73 & 318.88 & \textbf{87.25} \\
CoRE (Ours) & \textbf{49.31} & \textbf{310.10} & 84.06 \\
\bottomrule
\end{tabular}
\caption{Failure detection results with Stanford Cars as the ID dataset, averaged over the four standard OOD datasets. CoRE uses $k=12$. Best results are in bold.}
\label{tab:supp_cars}
\end{table}

\section{Effect of the Failure Mixture Ratio}
\label{sec:mixture_ratio}
Following the protocol of RCL~\cite{rcl}, the main experiments form the failure set from equal numbers of misclassified ID and OOD samples.
Since the composition of failures is unknown at deployment, we vary the share of OOD samples in the failure set from 0\%, where it contains only misclassified ID samples, to 100\%, where it contains only OOD samples, and compare CoRE with MCM and LogitGap on the standard benchmark with CLIP ViT-B/16.
For each OOD dataset and each ratio, the failure set is made as large as the available samples allow, so that one of the two groups is used in full and the other is randomly subsampled to match the ratio with the same random seed as in the main experiments, while all correctly classified ID samples are retained.
The size of the failure set therefore differs across ratios, and at a share of 50\% the construction coincides with the balanced protocol of the main paper.
All results are averaged over the four OOD datasets of the standard benchmark.

\begin{table}[t]
\centering
\small
\setlength{\tabcolsep}{0.6mm}
\begin{tabular}{ll cccccc}
\toprule
Metric & Method & 0 & 20 & 40 & 60 & 80 & 100 \\
\midrule
\multirow{3}{*}{FPR95$\downarrow$}
& MCM      & 81.61 & 78.83 & 74.94 & 68.33 & 54.85 & \textbf{28.03} \\
& LogitGap & 80.31 & 77.52 & 72.72 & 66.18 & 53.21 & 30.11 \\
& CoRE (Ours) & \textbf{72.68} & \textbf{69.66} & \textbf{66.07} & \textbf{60.96} & \textbf{52.42} & 38.16 \\
\midrule
\multirow{3}{*}{AUROC$\uparrow$}
& MCM      & 70.17 & 74.92 & 79.72 & 84.41 & 89.11 & \textbf{93.90} \\
& LogitGap & 72.05 & 76.38 & 80.75 & 85.01 & \textbf{89.30} & 93.65 \\
& CoRE (Ours) & \textbf{76.59} & \textbf{79.63} & \textbf{82.66} & \textbf{85.64} & 88.64 & 91.68 \\
\midrule
\multirow{3}{*}{AURC$\downarrow$}
& MCM      & 201.01 & 217.04 & 203.61 & 120.14 & 71.01 & \textbf{38.58} \\
& LogitGap & 191.15 & 208.24 & 197.02 & 116.89 & \textbf{70.18} & 39.60 \\
& CoRE (Ours) & \textbf{164.86} & \textbf{185.89} & \textbf{182.00} & \textbf{111.15} & 71.25 & 45.67 \\
\bottomrule
\end{tabular}
\caption{Failure detection performance under different mixture ratios of the failure set with CLIP ViT-B/16 on the standard benchmark (ID: ImageNet-1k), averaged over the four OOD datasets. Each column gives the share of OOD samples in the failure set in percent, where 0 corresponds to misclassified ID samples only and 100 to OOD samples only. Best results in each column are in bold. Metrics should be compared within each column.}
\label{tab:mixture_ratio}
\end{table}

Table~\ref{tab:mixture_ratio} shows that CoRE is the best score on all three metrics for OOD shares from 0\% to 60\%, a range that contains the balanced protocol of the main paper.
Over this range, CoRE reduces the FPR95 by 5.22 to 7.86 and improves the AUROC by 0.63 to 4.54 over LogitGap.
At 80\% the three scores are comparable, as CoRE retains the lowest FPR95 while LogitGap attains a higher AUROC by 0.66.
Only when the failure set contains OOD samples alone, where the task reduces to pure OOD detection, does MCM become the best score, with CoRE behind it by 10.13 FPR95 and 2.22 AUROC.

These results show that CoRE handles both failure types with a single score.
It rejects misclassified ID samples, which magnitude-based scores designed for OOD detection tend to accept, while still separating OOD inputs well enough to remain the best or comparable to the best score up to an OOD share of 80\%.
A magnitude-based score becomes preferable across all three metrics only when failures consist exclusively of OOD inputs.

\section{Removal-Only Variant}
\label{sec:removal_only}
Equation~(6) of the main paper changes two things at once, as it removes the predicted class and admits the $(k{+}1)$-th ranked class so that the support keeps its size.
To separate the two, we evaluate a removal-only variant that computes $H_1$ over the classes ranked from second to $k$-th, without admitting the $(k{+}1)$-th class, and leaves $H_0$ unchanged.
Table~\ref{tab:removal_only} shows that the performance is preserved without the $(k{+}1)$-th class on the standard benchmark with both backbones, as the variant stays within 0.21 AUROC and 0.51 FPR95 of CoRE and is, if anything, marginally better.
The failure signal therefore originates from the removal of the predicted class itself, and admitting the $(k{+}1)$-th class is a normalization choice rather than a source of performance.
Entropies measured on supports of different sizes have different maxima, $\log_2 k$ and $\log_2 (k{-}1)$, so their difference would carry an offset caused by the change of the support size alone, whereas keeping the support size fixed makes the difference zero for a uniform distribution and lets a positive value be read directly as a flattening of the distribution.

\begin{table}[t]
\centering
\small
\setlength{\tabcolsep}{5pt}
\begin{tabular}{llccc}
\toprule
Backbone & Variant & FPR$\downarrow$ & AURC$\downarrow$ & AUROC$\uparrow$ \\
\midrule
\multirow{2}{*}{ViT-B/16}
 & Removal-only & 63.33 & 140.00 & 84.30 \\
 & CoRE         & 63.84 & 140.86 & 84.14 \\
\midrule
\multirow{2}{*}{ViT-B/32}
 & Removal-only & 64.35 & 153.39 & 83.84 \\
 & CoRE         & 64.79 & 154.41 & 83.63 \\
\bottomrule
\end{tabular}
\caption{Removal-only variant of CoRE on the standard benchmark (ID: ImageNet-1k), averaged over the four OOD datasets. Removal-only computes $H_1$ over the classes ranked from second to $k$-th without admitting the $(k{+}1)$-th class, whereas CoRE computes it over the classes ranked from second to $(k{+}1)$-th as in Eq.~(6) of the main paper.}
\label{tab:removal_only}
\end{table}

\section{Comparison with Margin-Based Scores}
CoRE measures how the probability mass is redistributed among the top ranked classes once the predicted class is removed, and a natural question is whether the same information is already captured by margin-based scores that summarize the gap between the top classes. 
We compare CoRE against the top-2 probability margin and LogitGap~\cite{logitgap}, where all scores are computed from the same logits, prompts, temperature, candidate set size, evaluation subsets, and random seed, so that the comparison isolates the score design itself. 
Following the unified evaluation protocol adopted in the main paper, which is based on the MCM~\cite{mcm} protocol, all scores in this section are computed at $\tau=1$.
Table~\ref{tab:supp_margin_comparison} reports the average FD results over the standard OOD benchmark.
CoRE achieves the best AUROC on both backbones, surpassing the top-2 margin by 4.11 on ViT-B/16 and by 4.92 on ViT-B/32, and it also attains the best AURC.
CoRE outperforms LogitGap on every metric and both backbones, which shows that its advantage over margin-based summaries originates from the score design.
The top-2 margin obtains a lower FPR95 than CoRE.
The contrast between the metrics indicates where each score separates correct predictions from failures.
FPR95 evaluates a single operating point at which 95 percent of failures are rejected, whereas AUROC integrates over all thresholds and measures the overall quality of the ranking.
The margin therefore performs better at this specific operating point, while CoRE provides a more reliable overall ranking, which is the property that matters when the acceptance threshold is determined by the requirements of the application rather than fixed in advance.

\begin{table}[t!]
\centering
\small
\setlength{\tabcolsep}{0.8mm}
{
\begin{tabular}{l ccc}
\toprule
Method & FPR$\downarrow$ & AURC$\downarrow$ & AUROC$\uparrow$ \\
\midrule
\multicolumn{4}{c}{ViT-B/16} \\
\midrule
Top-2 margin & \textbf{59.84} & 150.94 & 80.03 \\
LogitGap & 69.96 & 150.85 & 82.87 \\
CoRE (Ours) & 63.84 & \textbf{140.86} & \textbf{84.14} \\
\midrule
\multicolumn{4}{c}{ViT-B/32} \\
\midrule
Top-2 margin & \textbf{61.82} & 168.36 & 78.71 \\
LogitGap & 70.06 & 162.69 & 82.80 \\
CoRE (Ours) & 64.79 & \textbf{154.41} & \textbf{83.63} \\
\bottomrule
\end{tabular}}
\caption{Comparison with margin-based scores on the standard OOD benchmark with ImageNet-1k as the ID dataset. Results are averaged over the datasets of the benchmark. All scores are computed at the unified setting of $\tau=1$. Bold marks the best result in each column within each backbone.}
\label{tab:supp_margin_comparison}
\end{table}

\paragraph{Conceptual difference from the margin.}
The top-2 margin is a single value, the gap between the first- and second-ranked classes. 
CoRE instead asks whether, once the predicted class is removed, the runner-up blends into the remaining candidates, as for a correct prediction, or still stands out, as for a misclassified ID sample, and it answers this through the difference between the entropies of two windows that include the classes ranked from second to $(k{+}1)$-th. 
The margin thus compares the predicted class with a single competitor, the runner-up, whereas CoRE compares it with the whole range of classes that the model actually confuses on ID data, namely the $k-1$ competitors determined by Eq.~(7) of the main paper.

\paragraph{Theoretical comparison.}
The top-2 margin is $M_2=p_{(1)}-p_{(2)}$, a function of the two values $(p_{(1)},p_{(2)})$ alone. With the notation of Sec.~\ref{sec:decomposition}, CoRE is
\begin{equation*}
S=(m-\alpha)\,H(\boldsymbol{\pi})-\bigl[h(m)-h(\alpha)\bigr],
\end{equation*}
where $m$ is the share of the predicted class within the top-$k$ candidates, $\alpha$ is the share of the $(k{+}1)$-th class in the window without the predicted class, $\boldsymbol{\pi}$ is the renormalized distribution over the classes ranked from second to $k$-th, and $h$ is the binary entropy. 
$H(\boldsymbol{\pi})$ measures how evenly the probability is spread among the classes ranked from second to $k$-th, and it is at most $\log_2(k-1)$. For fixed $m$ and $\alpha$, we have $\partial S/\partial H(\boldsymbol{\pi})=m-\alpha\ge 0$, so $S$ is non-decreasing in $H(\boldsymbol{\pi})$, and its rate of increase is $m-\alpha$, the difference between the share of the predicted class and that of the $(k{+}1)$-th class.

Consider two inputs that have the same $p_{(1)}$ and $p_{(2)}$ but different probabilities below the runner-up. 
The margin $M_2$ is identical for the two inputs, whereas $S$ can differ. In particular, when the probability mass is redistributed only among the classes ranked from third to $k$-th, $m$ and $\alpha$ are unchanged, and $S$ changes with $H(\boldsymbol{\pi})$ by exactly $m-\alpha$ times the change in $H(\boldsymbol{\pi})$. 
The expression $M_2=p_{(1)}-p_{(2)}$ contains no term for the shape of the distribution among the competitors, so its value does not change however the probabilities of the classes ranked below the runner-up are spread. 
CoRE therefore reads information that the margin does not access, namely the shape of the probability distribution among the competitors of the predicted class.

\begin{table}[t]
\centering
\footnotesize
\setlength{\tabcolsep}{4pt}
\begin{tabular}{lccc}
\toprule
Method & FPR$\downarrow$ & AURC$\downarrow$ & AUROC$\uparrow$ \\
\midrule
\multicolumn{4}{c}{\textit{ViT-B/16}} \\
\midrule
LogitGap    & 69.95 $\pm$ 0.09 & 151.02 $\pm$ 0.12 & 82.84 $\pm$ 0.03 \\
CoRE (Ours) & \textbf{63.84} $\pm$ 0.13 & \textbf{141.06} $\pm$ 0.22 & \textbf{84.11} $\pm$ 0.04 \\
\midrule
\multicolumn{4}{c}{\textit{ViT-B/32}} \\
\midrule
LogitGap    & 70.12 $\pm$ 0.14 & 162.37 $\pm$ 0.52 & 82.85 $\pm$ 0.07 \\
CoRE (Ours) & \textbf{64.42} $\pm$ 0.22 & \textbf{153.83} $\pm$ 0.43 & \textbf{83.70} $\pm$ 0.06 \\
\bottomrule
\end{tabular}
\caption{Failure detection results over five subsampling seeds $\{0, 1, 2, 42, 100\}$ on the standard benchmark (ID: ImageNet-1k), averaged over the four OOD datasets. Results are reported as mean $\pm$ standard deviation. Best results are in bold.}
\label{tab:seed}
\end{table}

\section{Robustness to the Subsampling Seed}
\label{sec:seed}
CoRE is deterministic given the frozen model and a fixed candidate set size, so the only source of randomness in our evaluation is the balanced subsampling of the failure set described in Sec.~\ref{sec:eval_metric}. 
To verify that our conclusions do not depend on a particular draw, we repeat the evaluation on the standard benchmark with five subsampling seeds, $\{0, 1, 2, 42, 100\}$, following the practice of RCL~\cite{rcl} of reporting the mean and standard deviation over five runs. 
All other settings are identical to the main experiments, including the candidate set size $k=35$, which is estimated once and held fixed. CoRE and LogitGap~\cite{logitgap}, the strongest baseline, are evaluated on exactly the same subsamples for each seed, and the ID accuracy is unaffected by the seed since subsampling changes only the composition of the failure set.

Table~\ref{tab:seed} reports the results averaged over the four OOD datasets. 
The standard deviation of CoRE is small on both backbones, at most 0.22 in FPR95, 0.06 in AUROC, and 0.43 in AURC, and the single-run values of the main experiments, which correspond to seed 42, lie within two standard deviations of the five-seed means for every metric. 
The advantage over LogitGap is preserved in the mean. 
CoRE reduces the average FPR95 by 6.11 and the average AURC by 9.96 and improves the average AUROC by 1.27 on ViT-B/16, and the corresponding gains on ViT-B/32 are 5.70, 8.54, and 0.85. 
The performance gaps between CoRE and LogitGap are substantially larger than the observed run-to-run variations across all three metrics and both backbones.
These results indicate that the improvements reported in the main experiments are robust to the choice of subsampling seed.

\section{Limitations and Future Work.} 
While CoRE requires no additional model training or auxiliary samples at inference, the score relies on the fine-grained structure of the softmax distribution, so it loses its discriminative power when a low temperature saturates the distribution, as analyzed in Sec.~\ref{sec:temp_scale}.
CoRE is also less effective than magnitude-based scores when failures consist almost entirely of OOD inputs, as shown in the supplementary material.
The candidate set size $k$ is currently estimated from labeled ID training data and fixed globally across all inputs, and we leave its data-free and input-adaptive determination to future work.

\section{Adaptation and Analysis of RankFeat}
\label{app:rankfeat}

\paragraph{Implementation of RankFeat on Zero-Shot CLIP}
RankFeat~\cite{rankfeat} is originally proposed for supervised classifiers and removes the rank-1 component from the feature map of a late block, where the ViT version of the official implementation applies the removal to the output of the penultimate transformer block.
We reproduce this algorithmic structure on the CLIP vision encoder as faithfully as possible.
Given the token sequence produced by the penultimate transformer block, including the CLS and patch tokens, we compute the singular value decomposition of the token matrix and subtract the rank-1 component corresponding to the largest singular value.
The perturbed sequence is then passed through the remaining final block, the post-layernorm, and the visual projection to obtain the image embedding, and the energy score is computed as the log-sum-exp over the cosine similarities between this embedding and the text embeddings of the label space.
The block index, the location of the rank-1 removal, and the score computation all follow the official ViT implementation, and we separately verified that our forward pass is numerically identical to the official one.

\paragraph{Analysis of RankFeat on Zero-Shot CLIP}
RankFeat presumes that the dominant singular direction of the feature map carries OOD-specific information, so that removing it perturbs OOD inputs while leaving ID predictions largely intact.
On CLIP, however, measured on 2{,}000 images sampled from each of ImageNet and the standard OOD benchmark, the rank-1 removal collapses the ID accuracy from 67.45\% to 8.05\% and flips 90.90\% of ID predictions, barely distinguishable from the flip rates of 92.50--99.65\% on OOD data.
The rank-1 component of CLIP features thus carries the zero-shot classification signal itself rather than an OOD-specific one, so its removal degrades every input indiscriminately and the assumptions behind scores designed for supervised classifiers do not transfer to zero-shot VLMs.